\pdfoutput=1

\RequirePackage{fix-cm}
\documentclass[11pt]{article}

\PassOptionsToPackage{dvipsnames,table}{xcolor}
\usepackage[preprint]{acl}

\usepackage{times}
\usepackage{latexsym}
\usepackage[T1]{fontenc}
\usepackage[utf8]{inputenc}
\usepackage{microtype}
\usepackage{inconsolata}
\usepackage{graphicx}
\graphicspath{{figures/}}

\usepackage{amsmath,amssymb,amsthm,mathtools}
\usepackage{bm}
\usepackage{dsfont}
\usepackage{nicefrac}

\usepackage{booktabs,multirow,makecell,tabularx,array}
\usepackage{subcaption}
\usepackage{algorithm}
\usepackage{algpseudocode}
\usepackage{listings}
\usepackage{upquote}
\usepackage{enumitem}
\usepackage{stfloats}
\usepackage{xspace}
\usepackage{xurl}
\makeatletter
\renewcommand{\theHALG@line}{\thealgorithm.\arabic{ALG@line}}
\newenvironment{smallmath}{%
  \begingroup
  \edef\@savedbs{\the\baselineskip}%
  \small
  \setlength{\baselineskip}{\@savedbs}%
}{\endgroup}
\makeatother
\usepackage[capitalize,noabbrev,nameinlink]{cleveref}
\crefname{appendix}{Appendix}{Appendices}
\Crefname{appendix}{Appendix}{Appendices}

\newcommand{\method}{\textsc{Saber}\xspace}
\newcommand{\pytitleicon}{\raisebox{-0.16em}{\includegraphics[height=0.92em]{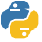}}}
\newcommand{\paltitleicon}{\raisebox{-0.08em}{\includegraphics[height=0.74em]{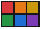}}}
\newcommand{\palettealignedlogo}{%
  \paltitleicon\hspace{0.18em}%
  \textcolor[HTML]{D9383A}{Pa}%
  \textcolor[HTML]{E67A19}{let}%
  \textcolor[HTML]{C9980B}{te}%
  \textcolor{InkDark}{-}%
  \textcolor[HTML]{269646}{Ali}%
  \textcolor[HTML]{206ED4}{gn}%
  \textcolor[HTML]{7B3BB5}{ed}%
}
\newcommand{\painter}{\textsc{PixelPainter}\xspace}
\newcommand{\palenc}{\textsc{PaletteEncoder}\xspace}

\newcommand{\codesm}[1]{\texttt{\footnotesize #1}}

\newcommand{\painttok}{\texttt{\footnotesize <|paint|>}\xspace}

\definecolor{InkDark}{HTML}{18181B}
\definecolor{OceanBlue}{HTML}{1F5A96}
\definecolor{OceanBg}{HTML}{F2F2F5}
\definecolor{TealMid}{HTML}{177575}
\definecolor{NeutralSlate}{HTML}{52525B}
\definecolor{AlgComment}{HTML}{6E7681}
\definecolor{SoftGray}{HTML}{F7F7F8}
\definecolor{BorderGray}{HTML}{D4D4D8}

\definecolor{ModPalInk}{HTML}{8B5E1A}
\definecolor{ModAInk}{HTML}{235789}
\definecolor{ModBInk}{HTML}{176B61}
\definecolor{ModCInk}{HTML}{252A38}
\definecolor{ModDInk}{HTML}{5E3A87}
\definecolor{ModEInk}{HTML}{942F38}

\newcommand{\R}{\mathbb{R}}

\newcommand{\E}{\mathbb{E}}
\newcommand{\indicator}{\mathds{1}}

\DeclareMathOperator*{\argmax}{arg\,max}
\DeclareMathOperator{\softmax}{softmax}
\DeclarePairedDelimiter{\norm}{\lVert}{\rVert}

\newcommand{\ctxt}{c_{\mathrm{txt}}}
\newcommand{\cG}{\mathcal{G}}
\newcommand{\cW}{\mathcal{W}}
\newcommand{\cE}{\mathcal{E}}
\newcommand{\cL}{\mathcal{L}}
\newcommand{\cP}{\mathcal{P}}
\newcommand{\Kpal}{\mathbf{K}_{\mathrm{pal}}}
\newcommand{\Qpix}{\mathbf{Q}_{\mathrm{pix}}}
\newcommand{\Evlm}{\mathbf{E}_{\mathrm{vlm}}}
\newcommand{\hpaint}{\mathbf{h}_{\mathrm{paint}}}

\newcommand{\gcond}{\mathbf{g}_{\mathrm{cond}}}
\newcommand{\Imac}{I_t^{\mathrm{mac}}}
\newcommand{\cvec}{\mathbf{c}}
\newcommand{\pcol}{p_{\mathrm{color}}}

\newcommand{\mypara}[1]{\par\vspace{4pt plus 1.5pt minus 0.5pt}\noindent\textbf{#1.}\hspace{0.4em}}
\newcommand{\modpara}[3]{\par\vspace{4pt plus 1.5pt minus 0.5pt}\noindent\textbf{\textcolor{#1}{[#2]}\hspace{0.35em}#3.}\hspace{0.4em}}
\algrenewcommand{\algorithmiccomment}[1]{\hfill{\color{AlgComment}\itshape$\triangleright$\,#1}}
\newcommand{\alglinecomment}[1]{\Statex\hspace{\algorithmicindent}{\color{AlgComment}\itshape$\triangleright$\,#1}}

\lstdefinestyle{pymono}{
  language=Python,
  basicstyle=\ttfamily\footnotesize\linespread{0.96}\selectfont\color{InkDark},
  keywordstyle=\bfseries\color{InkDark},
  commentstyle=\color{NeutralSlate},
  stringstyle=\color{NeutralSlate},
  backgroundcolor=\color{SoftGray},
  frame=single,
  rulecolor=\color{BorderGray},
  framerule=0.5pt,
  framesep=3.5pt,
  xleftmargin=4pt,
  xrightmargin=4pt,
  aboveskip=3pt,
  belowskip=3pt,
  showstringspaces=false,
  columns=fullflexible,
  keepspaces=true,
  upquote=true,
  breaklines=false,
  captionpos=b,
}
\hypersetup{
  pdftitle={SABER: Hierarchical Macro-to-Micro 2D Sprite Animation via Programmatic Block Editing and Palette-Aligned Pixel Refinement},
}

\newcommand{\figpainterwidth}{0.92\textwidth}

\title{SABER: Hierarchical Macro-to-Micro 2D \underline{S}prite \underline{A}nimation via\\
  \pytitleicon\hspace{0.15em}Programmatic \underline{B}lock \underline{E}diting and \palettealignedlogo\ Pixel \underline{R}efinement}

\author{
  Jiashu Pu$^{*}$ \quad Ling Cheng \quad Qian Shao \\
  Independent Researcher \\
  \texttt{iamlxb3@gmail.com} \quad \texttt{puffercling@gmail.com} \quad \texttt{rhapsody202001@gmail.com}
}

\begin{document}
\maketitle
\begingroup\renewcommand\thefootnote{$^{*}$}\begin{NoHyper}\footnotetext{Corresponding author.}\end{NoHyper}\endgroup

\begin{abstract}
2D pixel-art sprite animation is essential to 2D game development, yet frame-by-frame hand-drawing scales poorly for growing indie teams.
To improve indie art production, we train models to animate an artist-approved initial frame from a text motion prompt.
Existing methods face trade-offs: rigging limits non-rigid motion, 3D-to-2D pixelation adds overhead, and diffusion can drift in palette and alpha.
We present \method, a macro-to-micro framework that recasts sprite animation as vision-language model (VLM) code generation plus discrete-palette 2D refinement.
For training, instead of pure pixel supervision, a multimodal coding agent inspects each animation, writes and verifies Python block-editing scripts against ground truth, and isolates remaining differences as localized pixel-edit labels.
At inference, \method recursively bisects frames from the midpoint: a VLM writes a short script for reusable structure, and \painter---a $200$M-parameter CNN--Transformer--U-Net editor---refines non-rigid details via an edit gate and discrete palette pointer.
On an $11$-game benchmark, \method beats strong baselines by $+24.8$ points on average, generating an animation in just $1.17$\,s ($8$B VLM) on one RTX~3090---dozens of times faster than commercial APIs.
\end{abstract}

\section{Introduction}
\label{sec:introduction}

Generating 2D pixel-art sprite sequences is essential to 2D game production.
Between $2023$ and $2026$, annual Steam releases more than doubled to $34{,}128$, with \emph{Pixel Graphics} titles climbing just as steeply to $6{,}270$.\footnote{SteamDB (Dec.\ 2026): all (\url{https://steamdb.info/stats/releases}) and pixel (\url{https://steamdb.info/tag/3964}).}
Nearly all come from resource-constrained indie developers, over half working solo or in teams of twenty or fewer.\footnote{VG Insights 2024 (\url{https://vginsights.com}); GDC 2025 (\url{https://gdconf.com}).}
Hand-drawing sprites with $1$-px outlines, discrete palettes, and hard alpha~\citep{williams2009animators,silber2015pixelart} scales poorly, giving AI clear practical value.

Automating pixel animation is hard because game art reflects aesthetic preference rather than a single right answer.
While off-the-shelf multimodal agents are readily available, zero-shot prompting misses subtle style cues and frozen weights homogenize outputs~\citep{doshi2024generative,padmakumar2024diversity,anderson2024homogenization}.
Such homogenization hurts discoverability when distinctive art must stand out amid $34{,}000{+}$ annual launches.\footnote{Indie publishing analyses highlight cohesive art for discoverability: \url{https://howtomarketagame.com}.}
Overcoming this requires fine-tuning on studio exemplars~\citep{hu2022lora,ruiz2023dreambooth,sohn2023styledrop}.
Yet existing 2D workflows still face sharp trade-offs: skeletal rigging via Spine, Live2D, or auto-riggers~\citep{poursaeed2020neuralpuppet,smith2023animated,wu2025aniclipart,gimbert2026spritetomesh} binds layered parts to rigid bones, losing exaggerated non-physical styling (squash-and-stretch, smears, turnarounds)~\citep{williams2009animators}, while sub-pixel rotation causes \emph{mixels}, blur, and off-palette colors.
Alternatively, 3D-to-2D pixelation~\citep{liu2025riganything,song2025puppeteer,gerstner2012pixelated} adds overhead and flicker, while end-to-end diffusion~\citep{spritesheetdiffusion2024,yang2024cogvideox,wang2025transpixeler,wu2025omnigen2} yields alpha halos, palette drift, and grid misalignment.

\begin{figure*}[t]
  \centering
  \includegraphics[width=0.94\textwidth]{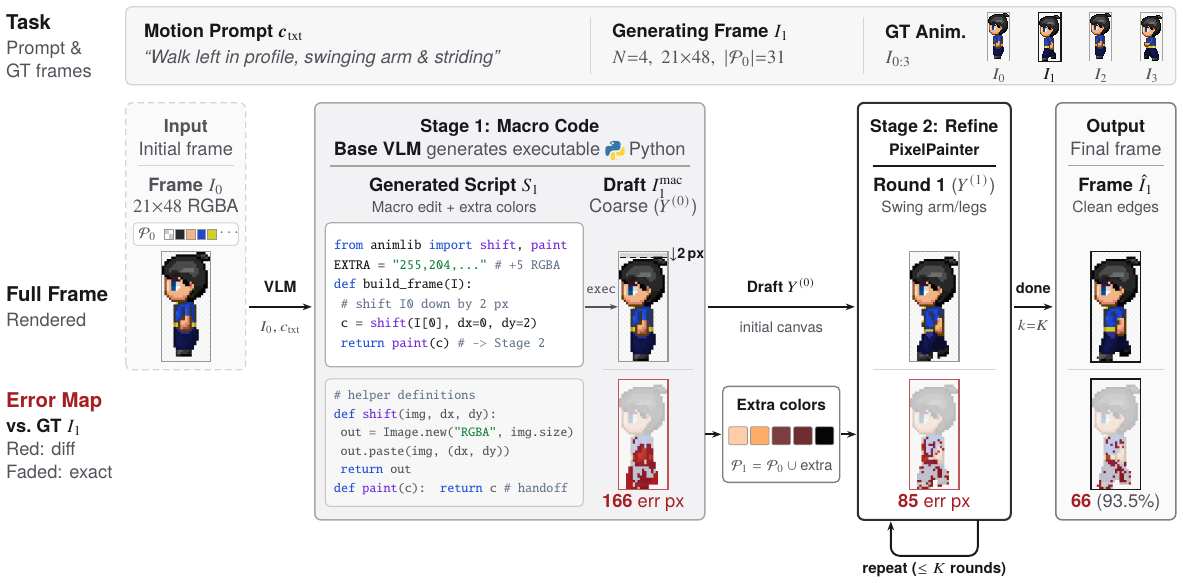}
  \caption{\textbf{Overview of \method generating one frame of a walk-left animation.}
  Stage~1 writes Python code for a coarse draft and extra colors; Stage~2 iteratively refines local pixels ($I$: RGBA frames; $Y$: palette-indexed canvases).}
  \label{fig:overview}
\end{figure*}

To automatically generate crisp, style-aligned sprite animations from an artist-approved initial frame and a text prompt while keeping character appearance fixed, \textbf{our key insight is to recast training supervision itself}.
Consecutive sprite frames mostly reuse rigid structure (shifted bodies, static torsos, mirrored limbs) and alter only sparse non-rigid regions.
Rather than predicting raw pixels from scratch, multimodal coding agents inspect sprite sheets and convert raw frames into \textbf{executable block-editing scripts plus sparse residual pixel labels}, offloading bulk structural reuse to deterministic code so neural models predict only sparse local edits.
Building on this supervision, we propose \method~(\cref{fig:overview}).
Across the animation, \method orders frames by recursive bisection from the midpoint so each frame sees past, future, and initial neighbors.
For each frame, Stage~1 uses a VLM to write a short macro script and declare extra colors, and Stage~2 runs a 2D pixel editor (\painter, \cref{fig:painter_arch}) that chooses which pixels to edit and picks colors from the discrete palette.

In summary, we make two contributions.
\textbf{First}, we introduce a novel agentic code-plus-residual supervision paradigm for 2D sprite animation.
\textbf{Second}, we design \method's two-stage architecture around this supervision and achieve strong results on an $11$-game walk-cycle test set:\footnote{Walk cycles are among the hardest 2D pixel-art animations, requiring opposite limb swings, weight shifts, and seamless looping on tiny grids where $1$-px errors break silhouettes or flicker~\citep{williams2009animators,silber2015pixelart}.} \method beats baselines by $+24.8$ points ($50.92$ vs.\ $26.14$, BF16) while running at ${\ge}\text{INT8}$ in $0.51$\,s ($2$B) and $1.17$\,s ($8$B) on one RTX~3090---dozens of times faster than commercial APIs.\footnote{PixelLab~v2 (\url{https://www.pixellab.ai}): $30$--$60$\,s/animation.}

\section{Related Work}
\label{sec:related_work}

Prior 2D pixel-art generation mainly targets static single frames: neural pixelization downsamples images into grid-aligned sprites~\citep{han2018pixelization,wu2022sprites}, while text-driven methods distill diffusion priors into palette-quantized grids~\citep{binninger2024sdpxl} and recent benchmarks evaluate pixel-by-pixel LLM generation~\citep{zhang2026pixelbench}, without modeling temporal motion.
\textbf{Multi-frame synthesis is far less explored.}
Pix2Pix-style GANs translate characters across fixed viewpoints~\citep{coutinho2022sprites} or complete missing cells in partially drawn sprite sheets~\citep{coutinho2024imputation}; RGBA U-Nets interpolate or extrapolate motion only from multiple keyframes~\citep{alonso2026directional}; and Sprite Sheet Diffusion~\citep{spritesheetdiffusion2024} requires explicit per-frame pose skeletons.
In game production, these setups remain costly to deploy---artists must hand-draw multiple reference frames, follow fixed sheet templates, or author skeletons that slow iteration and fail on non-humanoid sprites.
No prior published work generates a full pixel-art animation from a single initial frame and a text prompt---\method fills this practical gap.

\section{Task Formulation}
\label{sec:task_formulation}

\textbf{Our task is to generate a pixel-art sprite animation from a single initial frame and a motion prompt.}
Given an initial RGBA sprite $I_0 \in \{0,\dots,255\}^{H \times W \times 4}$, a motion prompt $\ctxt$, and an animation length $N \ge 2$, the goal is to generate the remaining frames $\hat{I}_{1:N-1} = (\hat{I}_1, \dots, \hat{I}_{N-1})$ on the same $H{\times}W$ grid with coherent motion, consistent identity, and crisp transparent edges (\cref{fig:overview}).

Pixel-art sprites use a compact discrete RGBA palette---including transparent $(0,0,0,0)$---to keep $1$-px outlines sharp.
Let $\cP_0$ be the distinct colors in $I_0$ and $\cP$ the animation's discrete palette ($\cP_0 \subseteq \cP$, allowing extra colors for revealed parts or effects).
Each frame $\hat{I}_t$ ($t \in \{1,\dots,N{-}1\}$) must stay on $\cP$ without soft halos or color drift:
\begin{equation}
  \label{eq:task}
  \hat{I}_t \in \cP^{H \times W}, \quad \cP_0 \subseteq \cP \subset \{0,\dots,255\}^4.
\end{equation}

\section{Method}
\label{sec:method}

\subsection{Dataset Construction}
\label{sec:dataset}

We use \textbf{Gemini~4~Neon}\footnote{\url{https://deepmind.google/models/gemini/}} to convert $4{,}115$ single-direction walking and running animations ($15{,}063$ target frames across $11$ pixel-art games; \cref{app:script_example}) into motion prompts and code-plus-residual supervision.
First, the agent views all $N$ frames side by side as an enlarged strip and writes an audited \textbf{motion prompt} $\ctxt$ covering appearance, facing direction, and gait.
Next, for each target frame $I_t$, it compares $I_t$ against previously available frames and writes a short \textbf{Python script} $S_t$ using grid primitives (shifts, block copy/flip, rigid part moves, color remapping).
Each script is run against $I_t$ and repaired until aligned, listing extra colors $\cP_t^{\mathrm{extra}} \subset \cP \setminus \cP_0$ at the top of $S_t$.

Executing $S_t$ produces a coarse draft $\Imac$ (\cref{fig:overview}, Stage~1): $S_t$ (with $\cP_t^{\mathrm{extra}}$) supervises Stage~1, and the pixel differences between $\Imac$ and $I_t$ supervise Stage~2.
By shifting a body by $1$\,px, copying a static torso, or flipping a left stride into a right stride, these short scripts reproduce $26.5\%$ of target frames exactly and match $86.0\%$ of pixels on the remaining frames.
Stage~2 only fixes small changing regions like capes, knees, and $1$-px outlines.

\subsection{Framework Overview}
\label{sec:overview}

Macro code captures rigid motion and block reuse concisely, whereas non-rigid deformations and $1$-px details are better refined in pixel space.
Forcing a VLM to also emit pixel edits faces two bottlenecks: (i)~autoregressive pixel decoding produces long, repetitive token sequences, and (ii)~representing 2D pixel edits as text operates outside the spatial image domain, causing optimization difficulty and overfitting under limited data.
We therefore propose \method, pairing a Base VLM ($f_\theta$) for macro edits with a lightweight 2D pixel editor (\cref{fig:overview}): an outer scheduler selects each frame and runs two stages (\cref{tab:notation}).

\mypara{Outer Loop: Coarse-to-Fine Frame Scheduler}
\begin{figure}[t]
  \centering
  \includegraphics[width=0.88\columnwidth]{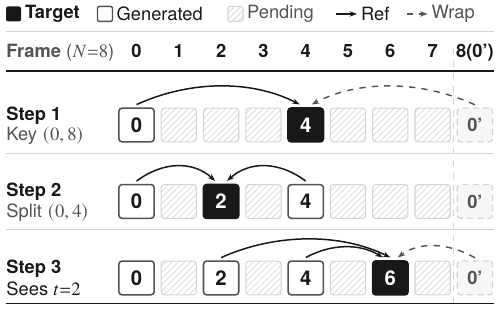}
  \caption{\textbf{Coarse-to-fine prediction order ($N{=}8$).}}
  \label{fig:order}
\end{figure}
Rather than generating frames left to right, we generate keyframes before in-betweens via recursive bisection (\cref{fig:order}): the scheduler picks the midpoint first and repeatedly splits the remaining intervals into order $\pi$.
For $N{=}8$, this gives $\pi = (4, 2, 6, 1, 3, 5, 7)$, so opposite-stride frame $t{=}6$ can directly see $t{=}2$ before in-betweens $1, 3, 5, 7$ are filled.
Starting from the generated frame set $\cG = \{0\}$, each step builds a $5$-frame window $\cW_t = (I_0, \hat{I}_{p_1}, \hat{I}_{p_2}, \hat{I}_{n_1}, \hat{I}_{n_2})$ from $\cG$: it keeps $I_0$ plus up to the two nearest past ($p_2 < p_1 < t$) and two nearest future ($t < n_1 < n_2$, wrapping $N \equiv 0$) frames, skipping empty slots early on.
Stages~1--2 then produce $\hat{I}_t$ from $\cW_t$ and update $\cG \leftarrow \cG \cup \{t\}$ (\cref{alg:overview}, \cref{app:multiround_exact}).

\mypara{Stage~1: Macro Code Editing (Base VLM)}
Given $(\cW_t, \ctxt, t, N)$, the Base VLM ($f_\theta$) writes a script $S_t$ and any extra colors $\cP_t^{\mathrm{extra}}$; if local edits remain, it stops at \painttok and passes its text-and-code hidden states $\Evlm$ (ending at $\hpaint = \Evlm[-1]$) to Stage~2.
Running $S_t$ on $\cW_t$ with executor $\cE$ produces the coarse draft $\Imac = \cE(S_t, \cW_t)$.
If \painttok is absent, Stage~2 is skipped and $\Imac$ is output as $\hat{I}_t$.

\mypara{Stage~2: Local Refinement (\painter)}
To fix local details left by Stage~1, \painter ($g_\phi$; \cref{sec:stage2_painter}) refines pixels strictly within the active union palette $\cP_t$.
Rather than raw RGBA frames $I \in \{0,\dots,255\}^{H \times W \times 4}$, Stage~2 edits a \emph{palette-indexed canvas} $Y \in \{0,\dots,|\cP_t|{-}1\}^{H \times W}$ storing an integer palette ID per pixel (whose RGBA value is $\cP_t[Y(u)]$).
Converting $\Imac$ to $Y^{(0)}$, \textsc{MultiRoundUpdate} (\cref{alg:multiround}) runs $g_\phi$ for up to $K$ rounds (\cref{sec:multiround}) and looks up $\cP_t[Y]$ to output $\hat{I}_t$.

\subsection{\painter: Pixel-Space Local Editor}
\label{sec:stage2_painter}

\begin{figure*}[t]
  \centering
  \includegraphics[width=\figpainterwidth]{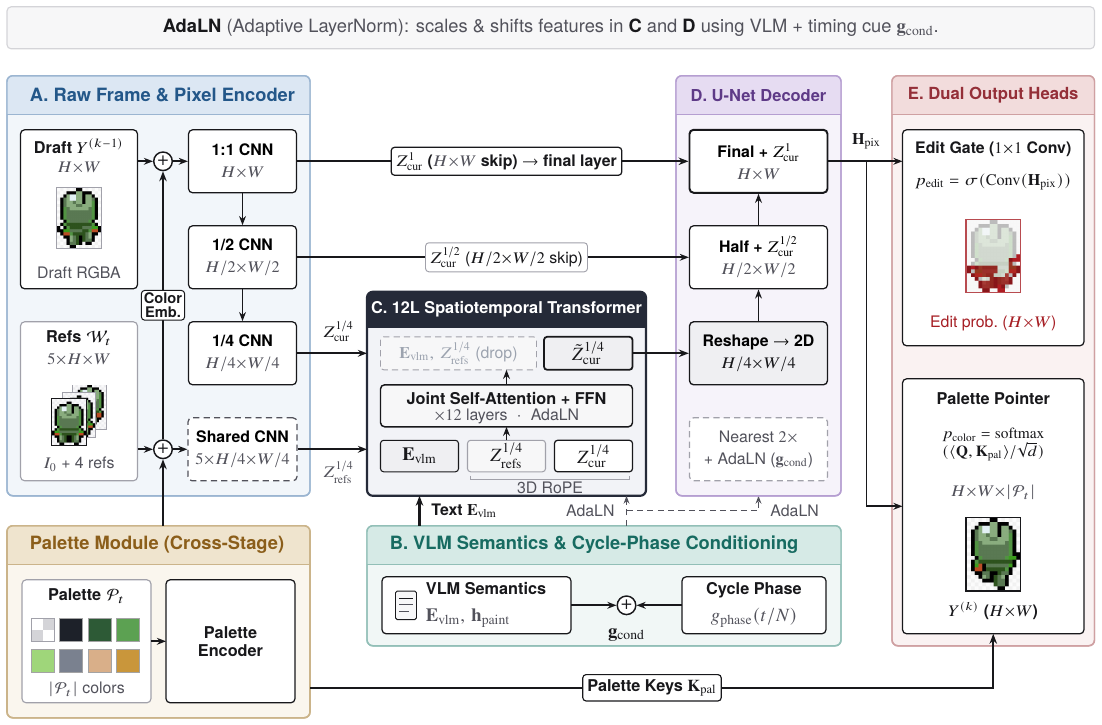}
  \caption{\textbf{\painter architecture ($g_\phi$) for one editing round on frame $t$ (\cref{eq:pp_pal,eq:pp_enc,eq:pp_cond,eq:pp_trans,eq:pp_dec,eq:pp_heads}).}}
  \label{fig:painter_arch}
\end{figure*}

\mypara{Input Sources}
In round $k$, $g_\phi$ (\cref{fig:painter_arch}) takes five inputs:
(1)~palette-indexed canvas $Y^{(k-1)} \in \{0,\dots,|\cP_t|{-}1\}^{H \times W}$ ($Y^{(0)}$ from $\Imac$),
(2)~reference window $\cW_t$,
(3)~active union palette $\cP_t$ (transparent $(0,0,0,0)$ at slot~$0$ plus colors from $I_0$, $\cW_t$, $\Imac$, and $\cP_t^{\mathrm{extra}}$),
(4)~VLM states $\Evlm$ over $(\ctxt, S_t)$ ending at $\hpaint{=}\Evlm[-1]$, and
(5)~cycle timing $(t, N)$ (phase $t/N \in [0, 1)$).

\mypara{End-to-End Single-Frame Forward Pass}
We decompose $g_\phi$ into neural sub-modules matching \cref{fig:painter_arch}, mapping $(Y^{(k-1)}, \cW_t, \cP_t, \Evlm, t, N)$ (with $\hpaint{=}\Evlm[-1]$) to edit probabilities $p_{\mathrm{edit}}$ and color probabilities $\pcol$:
\begin{smallmath}\allowdisplaybreaks[1]%
\begin{align}
  &\text{\parbox[t]{0.96\columnwidth}{\raggedright\fontsize{8.2}{9.6}\selectfont\textcolor{ModPalInk}{\textbf{Palette:}} \textcolor{NeutralSlate}{embed each color in $\cP_t$ into an input feature $\Kpal^{\mathrm{enc}}$ (for \textbf{A}) and a matching key $\Kpal$ (scored in \textbf{E} to pick colors):}}} \nonumber\\*[-1pt]
  &\enspace (\Kpal, \Kpal^{\mathrm{enc}}) = g_{\mathrm{pal}}\bigl(\cP_t, I_0, Y^{(k-1)}, \cW_t\bigr), \label{eq:pp_pal} \\[3pt]
  &\text{\parbox[t]{0.96\columnwidth}{\raggedright\fontsize{8.2}{9.6}\selectfont\textcolor{ModAInk}{\textbf{A:}} \textcolor{NeutralSlate}{encode the current draft at $1{:}1, 1/2, 1/4$ scales and each reference frame in $\cW_t$ at $1/4$ scale with a shared CNN:}}} \nonumber\\*[-1pt]
  &\enspace (Z_{\mathrm{cur}}^{1}, Z_{\mathrm{cur}}^{1/2}, Z_{\mathrm{cur}}^{1/4}) = g_{\mathrm{enc}}\bigl(Y^{(k-1)}, \Kpal^{\mathrm{enc}}\bigr), \nonumber\\*[-1pt]
  &\enspace Z_{\mathrm{refs}}^{1/4} = g_{\mathrm{enc}}\bigl(\cW_t, \Kpal^{\mathrm{enc}}\bigr), \label{eq:pp_enc} \\[3pt]
  &\text{\parbox[t]{0.96\columnwidth}{\raggedright\fontsize{8.2}{9.6}\selectfont\textcolor{ModBInk}{\textbf{B:}} \textcolor{NeutralSlate}{combine frame timing ($t/N$) and the VLM summary ($\hpaint$) into one AdaLN vector $\gcond$:}}} \nonumber\\*[-1pt]
  &\enspace \gcond = g_{\mathrm{phase}}(t/N) + g_{\mathrm{vlm}}(\hpaint), \label{eq:pp_cond} \\[3pt]
  &\text{\parbox[t]{0.96\columnwidth}{\raggedright\fontsize{8.2}{9.6}\selectfont\textcolor{ModCInk}{\textbf{C:}} \textcolor{NeutralSlate}{run joint self-attention over VLM, reference, and draft tokens, outputting only the updated draft tokens:}}} \nonumber\\*[-1pt]
  &\enspace \tilde{Z}_{\mathrm{cur}}^{1/4} = g_{\mathrm{tr}}\bigl([\Evlm; Z_{\mathrm{refs}}^{1/4}; Z_{\mathrm{cur}}^{1/4}], \gcond\bigr), \label{eq:pp_trans} \\[3pt]
  &\text{\parbox[t]{0.96\columnwidth}{\raggedright\fontsize{8.2}{9.6}\selectfont\textcolor{ModDInk}{\textbf{D:}} \textcolor{NeutralSlate}{reshape updated draft tokens back to a 2D map and upsample with $1/2$ and $1{:}1$ skip features to full pixel size:}}} \nonumber\\*[-1pt]
  &\enspace \mathbf{H}_{\mathrm{pix}} = g_{\mathrm{dec}}\bigl(\mathrm{Reshape}(\tilde{Z}_{\mathrm{cur}}^{1/4}), Z_{\mathrm{cur}}^{1/2}, Z_{\mathrm{cur}}^{1}, \gcond\bigr), \label{eq:pp_dec} \\[3pt]
  &\text{\parbox[t]{0.96\columnwidth}{\raggedright\fontsize{8.2}{9.6}\selectfont\textcolor{ModEInk}{\textbf{E:}} \textcolor{NeutralSlate}{for each pixel, predict whether to edit it ($p_{\mathrm{edit}}$) and match against $\Kpal$ to pick its color from $\cP_t$ ($\pcol$):}}} \nonumber\\*[-1pt]
  &\enspace p_{\mathrm{edit}} = g_{\mathrm{edit}}(\mathbf{H}_{\mathrm{pix}}), \nonumber\\*[-1pt]
  &\enspace \pcol = g_{\mathrm{ptr}}\bigl(\mathbf{H}_{\mathrm{pix}}, \Kpal\bigr). \label{eq:pp_heads}
\end{align}%
\end{smallmath}%

\begin{figure}[t]
  \centering
  \includegraphics[width=1.00\columnwidth]{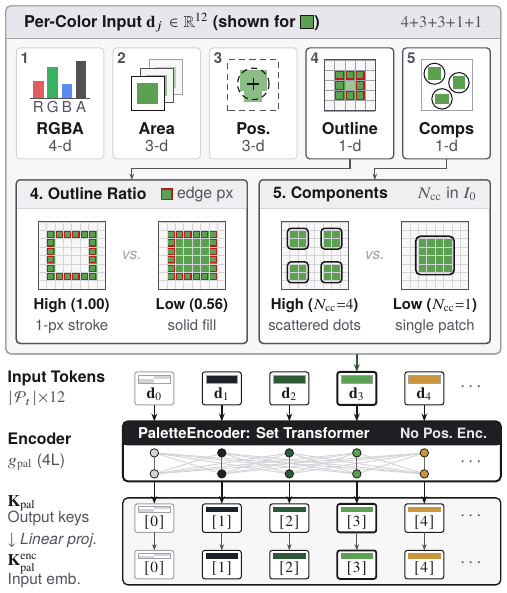}
  \caption{\textbf{\palenc ($g_{\mathrm{pal}}$).} $4$-layer Set Transformer mapping $\mathbf{d}_j \in \R^{12}$ to $(\Kpal[j], \Kpal^{\mathrm{enc}}[j])$.}
  \label{fig:pal_enc}
\end{figure}

\modpara{ModPalInk}{Palette}{Order-Free \palenc}
Raw RGBA values alone cannot distinguish similar shades with different structural roles (e.g., a $1$-px outline vs.\ interior shading), and $\cP_t$ varies in size and order across sprites.
In $g_{\mathrm{pal}}$ (\cref{eq:pp_pal}, \cref{fig:pal_enc}), we represent each color $j \in \cP_t$ by a $12$-d vector $\mathbf{d}_j$ from five cues:
(1)~normalized RGBA ($4$-d);
(2)~\emph{area coverage} ($3$-d) in $I_0$, $Y^{(k-1)}$, and the mean over $\cW_t \setminus \{I_0\}$;
(3)~\emph{foreground position} ($3$-d), normalized centroid and spread inside $I_0$'s foreground box;
(4)~\emph{outline ratio} ($1$-d), fraction of color~$j$'s pixels in $I_0$ touching a different color on any $4$-neighbor side (high for $1$-px strokes vs.\ low for solid fills); and
(5)~\emph{connected components} ($1$-d), counting $4$-connected regions $N_{\mathrm{cc}}$ of color~$j$ in $I_0$ (e.g., $N_{\mathrm{cc}}{=}1$ for one block vs.\ $4$ for scattered dots).
Our $4$-layer position-free Set Transformer~\citep{lee2019set} (\cref{app:painter_inputs}) is permutation-equivariant.
Its keys $\Kpal[j]$ (Module~\textbf{E}) and embeddings $\Kpal^{\mathrm{enc}}[j]$ (Module~\textbf{A}) follow the order of the input descriptors $\mathbf{d}_j$.

\modpara{ModAInk}{A}{Shared Multi-Scale Pixel Encoder}
Pixel editing faces a resolution trade-off: cross-frame attention over all $1{:}1$ pixels is costly, yet downsampling alone blurs $1$-px outlines.
Module~\textbf{A} ($g_{\mathrm{enc}}$, \cref{eq:pp_enc}) resolves this with one shared $3$-scale CNN ($1{:}1$, $1/2$, $1/4$).
At each pixel $u$, it combines raw RGBA ($\cP_t[Y(u)]$ for the draft), frame-type/timing channels (draft, $I_0$, or past/future reference; \cref{app:painter_inputs}), and the \palenc embedding $\Kpal^{\mathrm{enc}}[Y(u)]$.
Sharing one CNN across the draft $Y^{(k-1)}$ and all reference frames $\cW_t$ places every frame in a common feature space for direct cross-frame matching.
As outputs, all frames provide compact $1/4$-scale features ($Z_{\mathrm{cur}}^{1/4}, Z_{\mathrm{refs}}^{1/4}$) for joint attention in Module~\textbf{C}, while the draft $Y^{(k-1)}$ also keeps $1{:}1$ and $1/2$ skip maps ($Z_{\mathrm{cur}}^{1}, Z_{\mathrm{cur}}^{1/2}$) so Module~\textbf{D} restores exact $1$-px silhouettes.

\modpara{ModBInk}{B.1}{Cycle-Phase Conditioning}
Pose depends on cycle position (e.g., gathered feet at endpoints vs.\ wide strides mid-cycle).
We encode frame~$t$'s phase $p = t/N \in [0, 1)$ via periodic Fourier harmonics and a $2$-layer MLP:
\begin{smallmath}%
\begin{equation}
  \label{eq:phase_emb}
  g_{\mathrm{phase}}(p) = \mathrm{MLP}\!\bigl([p;\; (\sin 2\pi m p,\, \cos 2\pi m p)_{m=1}^{2}]\bigr).
\end{equation}%
\end{smallmath}%
Here $m{=}1$ separates opposite strides ($\sin 2\pi p{=}{\pm 1}$ at $p{=}1/4, 3/4$), while $m{=}2$ models cycle bobbing.

\modpara{ModBInk}{B.2}{VLM Semantic Representations}
Since $g_\phi$ has no language backbone, the Base VLM supplies action semantics (target motion $\ctxt$ and completed Stage~1 edits $S_t$) in two forms:
(1)~\textbf{Token states $\Evlm$:} linearly projected non-visual hidden states across $\ctxt$ and $S_t$, allowing visual tokens in Module~\textbf{C} to attend directly to specific motion cues and script operations; and
(2)~\textbf{Global state $\hpaint$:} the final vector at \painttok, projected via $g_{\mathrm{vlm}}(\hpaint)$ and added to $g_{\mathrm{phase}}(t/N)$ to form $\gcond$ (\cref{eq:pp_cond}).
We use $\gcond$ to modulate LayerNorm (Module~\textbf{C}) and MaskedGroupNorm (Module~\textbf{D}) via Adaptive LayerNorm (AdaLN), injecting global semantics into $1{:}1$ decoding (\cref{app:adaln}).

\modpara{ModCInk}{C}{Spatiotemporal--Semantic Transformer}
Visual features of $Y^{(k-1)}$ and $\cW_t$ alone carry no action intent, so we fuse them with $\Evlm$ via a DiT-style Transformer $g_{\mathrm{tr}}$~\citep{peebles2023dit} at $1/4$ resolution (\cref{eq:pp_trans}).
We concatenate $[\Evlm; Z_{\mathrm{refs}}^{1/4}; Z_{\mathrm{cur}}^{1/4}]$ for full joint self-attention: visual tokens use 3D RoPE~\citep{su2024roformer} over frame index and 2D patch coordinates to track motion across uneven bisection gaps (\cref{fig:3d_rope}, \cref{app:painter_inputs}), while $\Evlm$ omits RoPE to attend globally.
Each layer uses AdaLN with $\gcond$, and $g_{\mathrm{tr}}$ outputs only the updated draft tokens $\tilde{Z}_{\mathrm{cur}}^{1/4}$ for the decoder (\cref{fig:painter_arch}).

\modpara{ModDInk}{D}{Hierarchical U-Net Decoder}
We reshape $\tilde{Z}_{\mathrm{cur}}^{1/4}$ to a 2D map and upsample it to $H{\times}W$ via a $2$-stage U-Net decoder $g_{\mathrm{dec}}$ (\cref{eq:pp_dec}) using \emph{nearest-neighbor} $2\times$ upsampling so edges stay sharp.
At the $1/2$ and final $1{:}1$ layers, concatenating skips $Z_{\mathrm{cur}}^{1/2}$ and $Z_{\mathrm{cur}}^{1}$ produces $\mathbf{H}_{\mathrm{pix}}$, combining Module~\textbf{C}'s $1/4$-scale features with the draft's uncompressed $1$-px features.

\modpara{ModEInk}{E}{Dual Output Heads}
Two parallel heads on $\mathbf{H}_{\mathrm{pix}}$ (\cref{eq:pp_heads}) predict \emph{which pixels need editing} and \emph{which color in $\cP_t$ fills them}:
\begin{smallmath}%
\begin{align}
  p_{\mathrm{edit}}(u) &= \sigma\!\bigl(\mathrm{Conv}_{1\times 1}(\mathbf{H}_{\mathrm{pix}})(u)\bigr) \in [0, 1], \label{eq:edit_gate} \\
  \pcol(u)[j] &= \softmax_{j}\!\left(\frac{\langle \Qpix(u),\, \Kpal[j] \rangle}{\sqrt{d_{\mathrm{pal}}}}\right), \label{eq:pointer}
\end{align}%
\end{smallmath}%
where $u$ indexes grid pixels, $\Qpix(u) =\allowbreak \mathbf{W}_q \mathbf{H}_{\mathrm{pix}}(u) +\allowbreak \mathbf{b}_q$ is the pixel query, $0 \le j < |\cP_t|$, and $d_{\mathrm{pal}}$ is the width of $\Kpal$.
Here \cref{eq:edit_gate} is the \textbf{edit gate} ($g_{\mathrm{edit}}$), predicting the probability that pixel $u$ needs revision, and \cref{eq:pointer} is the \textbf{discrete palette pointer} ($g_{\mathrm{ptr}}$, \cref{fig:painter_arch}), predicting the probability $\pcol(u)[j]$ of filling pixel $u$ with the $j$-th color in $\cP_t$.
Scoring over $\Kpal$ rather than regressing continuous RGBA guarantees exact colors from $\cP_t$ for any palette size or order.

\subsection{Multi-Round Canvas Update}
\label{sec:multiround}

\begin{algorithm}[t]
\caption{Single-Frame Multi-Round Update}
\label{alg:multiround}
\footnotesize
\renewcommand{\arraystretch}{1.08}
\begin{algorithmic}[1]
  \Require Coarse draft $\Imac$, window $\cW_t$, palette $\cP_t$, states $\Evlm$, timing $(t, N)$; rounds $K$, threshold $\tau$
  \Ensure Refined RGBA frame $\hat{I}_t$
  \State $Y \leftarrow \textsc{IndexIntoPalette}(\Imac, \cP_t)$ \Comment{RGBA $\to$ IDs}
  \For{$k = 1, \dots, K$} \Comment{Up to $K$ refinement rounds}
    \alglinecomment{Predict $p_{\mathrm{edit}}$ and $\pcol$ (Eqs.~\ref{eq:pp_pal}--\ref{eq:pp_heads})}
    \State $(p_{\mathrm{edit}}, \pcol) \leftarrow g_\phi(Y, \cW_t, \cP_t, \Evlm, t, N)$
    \State $\Omega \leftarrow \bigl\{u \mid p_{\mathrm{edit}}(u) \ge \tau\bigr\}$ \Comment{Select pixels to edit}
    \State \textbf{if} $\Omega = \emptyset$ \textbf{then break} \Comment{Stop if no edits needed}
    \alglinecomment{Apply palette-pointer predictions to $\Omega$ in parallel}
    \State \textbf{parallel for} $u \in \Omega$: $Y(u) \leftarrow \argmax_{j} \pcol(u)[j]$
  \EndFor
  \State \Return $\hat{I}_t$, with $\hat{I}_t(u) = \cP_t[Y(u)]$ \Comment{Lookup RGBA}
\end{algorithmic}
\end{algorithm}

Because spotting localized errors in a rendered draft is easier than synthesizing every pixel flawlessly in one pass---a generation--verification gap exploited by iterative self-refinement~\citep{madaan2023selfrefine,song2025mindthegap}---Stage~2 runs repeated detection-and-editing passes (\cref{alg:multiround}).
In each round $k \le K$, we run $g_\phi$ on the current canvas $Y$: the edit gate selects pixels needing revision into $\Omega = \{u \mid p_{\mathrm{edit}}(u) \ge \tau\}$ (stopping early once $\Omega = \emptyset$), while the palette pointer predicts the most probable discrete color ID for each pixel ($\argmax_j \pcol(u)[j]$).
We apply these predicted colors to all pixels in $\Omega$ in parallel and feed the updated canvas back into $g_\phi$ for the next round.
Upon termination, palette lookup yields $\hat{I}_t(u) = \cP_t[Y(u)]$.

\section{Three-Phase Hierarchical Training}
\label{sec:training}

\mypara{Stage~1 Objective}
Stage~1 trains $f_\theta$ via autoregressive next-token prediction (NTP) using cross-entropy over script tokens $S_t = (s_{t,1}, \dots, s_{t,|S_t|})$:
\begin{smallmath}%
\begin{equation}
  \label{eq:code_loss}
  \cL_{\mathrm{code}}{=}{-}\tfrac{1}{|S_t|}\!\sum_{i=1}^{|S_t|}\!\log P_\theta(s_{t,i}{\mid}s_{t,<i},\cW_t^{\mathrm{gt}},\ctxt,t,N).
\end{equation}%
\end{smallmath}%
Any extra colors $\cP_t^{\mathrm{extra}}$ are serialized at the top of $S_t$ as \mbox{\codesm{EXTRA = "$r_1,g_1,b_1,a_1\;\dots$"}}, followed by the macro code and \painttok, so NTP jointly predicts all three (\cref{app:script_example}).

\mypara{Stage~2 Objective}
$g_\phi$ uses a four-term loss:
\begin{equation}
  \label{eq:painter_loss}
  \cL_{\mathrm{paint}} = \cL_{\mathrm{gate}} + \cL_{\mathrm{color}} + \cL_{\mathrm{bg}} + \lambda_{\mathrm{edge}}\cL_{\mathrm{edge}}.
\end{equation}
Given ground-truth canvas $Y_{\mathrm{gt}}$, the four terms supervise complementary aspects of pixel editing:
$\cL_{\mathrm{gate}}$ trains the edit gate $p_{\mathrm{edit}}$ to identify which draft pixels disagree with $Y_{\mathrm{gt}}$;
$\cL_{\mathrm{color}}$ trains the palette pointer $\pcol$ on mismatched pixels to choose the exact target color while penalizing distant RGBA shades more heavily than close ones;
$\cL_{\mathrm{bg}}$ suppresses opaque foreground predictions on transparent background pixels to prevent alpha halos; and
$\cL_{\mathrm{edge}}$ aligns horizontal and vertical neighboring-pixel color transitions with $Y_{\mathrm{gt}}$ to keep $1$-px outlines sharp.
Exact equations for all four terms and our training-time masking schedule are detailed in \cref{app:training_losses}.

\mypara{Phase~1: \painter Pretraining}
Initializing the $12$-layer bottleneck from EVA-02-Base~\citep{fang2024eva02} without VLM projections ($\gcond{=}g_{\mathrm{phase}}(t/N)$), we pretrain $g_\phi$ purely in visual space on $300\text{K}{+}$ augmented sprite-editing states constructed from the training split (augmentations in \cref{app:training_losses}).
Constructing perturbed coarse drafts $\tilde{Y}^{(0)}$ from shifted references or Stage~1 drafts, we minimize
\begin{smallmath}%
\begin{equation}
  \label{eq:pretrain_obj}
  \min_\phi\,\E\!\bigl[\cL_{\mathrm{paint}}(g_\phi(\tilde{Y}^{(0)}, \cW_t^{\mathrm{gt}}, \cP_t, t, N), Y_{\mathrm{gt}})\bigr]
\end{equation}%
\end{smallmath}%
to learn $1$-px outline, shading, and alpha priors.

\mypara{Phase~2: Script SFT \& Joint Tuning}
We fine-tune $f_\theta$ via LoRA~\citep{hu2022lora} under $\cL_{\mathrm{code}}$ (\emph{Step~2a}), then attach zero-initialized VLM projections to the pretrained $g_\phi$ and jointly fine-tune $(f_\theta, g_\phi)$ under $\cL_{\mathrm{code}} + \cL_{\mathrm{paint}}$ (\emph{Step~2b}).

\mypara{Phase~3: Multi-Round Self-Editing}
Phase~2 trains $g_\phi$ only on single-step drafts $Y^{(0)}$, creating exposure bias during multi-round refinement.
Freezing $f_\theta$, we fine-tune $g_\phi$ under $\cL_{\mathrm{paint}}$ via scheduled sampling~\citep{bengio2015scheduled}: we sample $k \in \{0,\dots,4\}$, run $g_\phi$ for $k$ rounds from $Y^{(0)}$ to produce its own intermediate canvas $\hat{Y}^{(k)}$ (without backpropagating through those $k$ rounds), and take one training step predicting the remaining fixes from $\hat{Y}^{(k)}$ to $Y_{\mathrm{gt}}$---teaching $g_\phi$ to correct its own earlier mistakes and stop once done (\cref{app:training_losses}).

\section{Experimental Setup}
\label{sec:experiments}

\subsection{Dataset}
\label{sec:exp_dataset}
Our benchmark comprises $4{,}115$ walking and running sprite animations ($19{,}178$ frames; mean $4.66$ frames/animation, $N \in [2, 12]$) from $11$ pixel-art games and sprite packs\footnote{Purchased commercial titles and open-source Tuxemon, Stendhal, and Solarus; raw datasets are not redistributed, and only qualitative comparison frames are shown for review.}: \emph{Pal98}, \emph{Infectonator~3}, \emph{Infectonator~HC}, \emph{Stardew Valley}, \emph{Tuxemon}, \emph{Stendhal}, \emph{Solarus}, \emph{Soul Knight}, \emph{Metal Slug}, \emph{Eastward}, and \emph{C1883}.
We split strictly by character identity (with crop-hash deduplication) so train, validation, and test contain completely distinct characters, yielding $3{,}995$ train ($4.65$ avg.), $76$ validation ($5.05$ avg.), and $44$ test animations ($5.27$ avg.; \cref{app:script_example}).

\subsection{Baselines}
\label{sec:exp_baselines}
Our single-frame task $(I_0, \ctxt, N)$ is simple and practical, requiring only an initial frame, a short motion prompt, and a frame count.
We therefore select the strongest baselines matching this exact setting across zero-shot and fine-tuned paradigms (all three open-weight diffusion models are fine-tuned on our $3{,}995$-animation training split):
\begin{itemize}[leftmargin=0pt, label={}, labelwidth=0pt, labelsep=0pt, itemindent=0pt, itemsep=2pt, topsep=2pt]
  \item \textbf{PixelLab~v2}: commercial RGBA pixel-art API queried with $I_0$ and English $\ctxt$ (no rewriting).
  \item \textbf{Gemini~4~Neon (Agent)}: zero-shot coding agent given $(I_0, \ctxt, N, \cP_0)$; writes Python scripts and self-refines on an $8\times$ preview.
  \item \textbf{CogVideoX1.5-5B-I2V}~\citep{yang2024cogvideox}: $5$B video model on English $\ctxt$, using $480{\times}480$ magenta letterboxing and flood-fill matting.
  \item \textbf{OmniGen2}~\citep{wu2025omnigen2}: unified $3$B VLM + $4$B DiT reading Chinese $\ctxt$; predicts all $N$ frames on one magenta grid, then chroma-keys.
  \item \textbf{TransPixeler}~\citep{wang2025transpixeler}: RGBA video model extending CogVideoX-$5$B with paired alpha tokens, aligned 3D RoPE, and grouped attention.
\end{itemize}
\mypara{Pixel-Art Post-Processing}
Since diffusion outputs suffer from soft alpha halos, chroma fringes, and off-palette blur, we report each fine-tuned diffusion model after pixel-art post-processing (hard alpha binarization, chroma cleanup, $\cP_0$ palette snapping, and flicker suppression; \cref{app:eval_metrics}) for fair comparison against their cleanest outputs.

\begin{table}[t]
  \centering
  \footnotesize
  \setlength{\tabcolsep}{4pt}
  \renewcommand{\arraystretch}{1.14}
  \begin{tabularx}{\columnwidth}{@{}Xcc@{}}
    \toprule
    \textbf{Method} & \textbf{Greedy} $\uparrow$ & \textbf{Best-of-5} $\uparrow$ \\
    \midrule
    \multicolumn{3}{@{}l}{\textit{Zero-Shot \& Commercial Baselines}} \\
    PixelLab v2                           & 13.94          & --- \\
    Gemini 4 Neon (Agent)                 & 28.23          & --- \\
    \midrule
    \multicolumn{3}{@{}l}{\textit{Fine-Tuned Generative Baselines (+post-proc)}} \\
    CogVideoX1.5-5B-I2V                   & 18.49          & 23.29 \\
    OmniGen2                              & 27.07          & 33.19 \\
    TransPixeler (RGBA)                   & 30.76          & 41.58 \\
    \midrule
    \rowcolor{OceanBg}
    \textbf{\method (2B, Ours)}           & \textbf{48.53} & \textbf{51.09} \\
    \rowcolor{OceanBg}
    \textbf{\method (8B, Ours)}           & \textbf{50.92} & \textbf{52.25} \\
    \bottomrule
  \end{tabularx}
  \caption{\textbf{Closed-loop test results ($44$ animations, $11$ games, $\uparrow$).} Fine-tuned baselines include pixel-art post-processing (raw scores in \cref{app:eval_metrics}); paid zero-shot APIs are run once as their low scores do not justify repeated API cost.}
  \label{tab:main_results}
\end{table}

\subsection{Evaluation and Hyperparameters}
\label{sec:exp_eval_hparams}
\mypara{Evaluation Protocol}
All models run closed-loop rollout from $(I_0, \ctxt, N)$ on the $44$ test animations, evaluated by $S_{\mathrm{anim}} = 100\,s_{\mathrm{pres}}(0.15 + 0.85\,s_{\mathrm{act}})$ (macro-averaged across $11$ games; \cref{app:eval_metrics}), which jointly assesses two core aspects of sprite-sheet quality:
\textbf{appearance preservation ($s_{\mathrm{pres}}$)} checks whether the character stays recognizable, sharp, and flicker-free across frames---combining DINOv2 identity~\citep{oquab2024dinov2,ruiz2023dreambooth}, silhouette IoU, stationary-region stability~\citep{ju2024pnp,huang2024vbench}, and crisp alpha/palette adherence~\citep{wang2025transpixeler};
\textbf{motion fidelity ($s_{\mathrm{act}}$)} combines motion-mask IoU, frame-delta accuracy, and perceptual similarity.
Prior work compares frames~\citep{spritesheetdiffusion2024} or measures optical flow~\citep{liu2024evalcrafter}.
Our perceptual score averages the clipped relative reductions in LPIPS~\citep{zhang2018lpips} and DreamSim~\citep{fu2023dreamsim} distances versus copying $I_0$.
We report \textbf{Greedy} and \textbf{Best-of-5} (max over $5$ rollouts).

\mypara{Training and Inference Hyperparameters}
We evaluate $8$B and $2$B Qwen3-VL-Instruct~\citep{bai2025qwen3vl} backbones with LoRA ($r{=}32, \alpha{=}64$), a $200$M-parameter \painter ($d_{\mathrm{pal}}{=}512$), and AdamW (cosine decay, $5\%$ warmup) at peak learning rates $2{\times}10^{-4}$ (Phase~1), $1{\times}10^{-4}$ (Step~2a), $(8{\times}10^{-6}, 4{\times}10^{-5})$ for $(f_\theta, g_\phi)$ (Step~2b), and $3{\times}10^{-5}$ (Phase~3), with $\lambda_{\mathrm{edge}}{=}0.25$, $K{=}2$, and $\tau{=}0.75$ (remaining loss weights in \cref{app:training_losses}).
In Step~2b and Phase~3, we select checkpoints maximizing $76$-animation validation rollout $S_{\mathrm{anim}}$.

\section{Results and Discussion}
\label{sec:results}

\mypara{Main Comparison}
\Cref{tab:main_results} reports closed-loop results on the $44$-animation test set.\footnote{All primary Greedy gains over fine-tuned baselines and ablations tested in \cref{tab:app_bootstrap} are statistically significant under a $10{,}000$-resample game-stratified paired bootstrap (\cref{app:eval_metrics}).}
As zero-shot references, PixelLab~v2 ($13.94$) and Gemini~4~Neon ($28.23$) illustrate what prompting alone cannot achieve: without training exemplars, zero-shot models cannot align to fine-grained, frame-by-frame aesthetic and motion preferences.
Among models fine-tuned on the same $3{,}995$-animation split, post-processing lifts diffusion by $+4.19$ to $+11.26$ points, yet CogVideoX1.5 ($18.49$), OmniGen2 ($27.07$), and TransPixeler ($30.76$) still trail heavily ($26.14$ mean across Gemini~4~Neon and the three diffusion models).
Under Best-of-5 ($5$ seeds), diffusion rises to $23.29$, $33.19$, and $41.58$, yet single-draw Greedy \method~($2$B: \textbf{48.53}, $8$B: \textbf{50.92}) still beats the strongest diffusion Best-of-5 ($41.58$) by $+6.95$ and $+9.34$ points.
With Best-of-5, \method~($8$B) reaches \textbf{52.25} ($+10.67$ vs.\ TransPixeler) and $2$B reaches \textbf{51.09} ($+9.51$; \cref{app:qualitative}).

\begin{table}[t]
  \centering
  \footnotesize
  \setlength{\tabcolsep}{4pt}
  \renewcommand{\arraystretch}{1.15}
  \begin{tabularx}{\columnwidth}{@{}Xcc@{}}
    \toprule
    \textbf{Ablation Variant} & $\bm{\Delta}$ \textbf{Greedy} & $\bm{\Delta}$ \textbf{Best-of-5} \\
    \midrule
    Monolithic single-VLM              & $-10.46$     & $-10.45$ \\
    w/o \painter (Stage~1)             & $-12.54$     & $-12.48$ \\
    w/o Multi-Round ($K{=}1$)          & $-0.22$      & $+0.88$ \\
    w/o Phase~3 Training ($K{=}1$)     & $-0.01$      & $+0.10$ \\
    w/o \painter Pretraining           & $-3.99$      & $-3.14$ \\
    \bottomrule
  \end{tabularx}
  \caption{\textbf{Ablations (vs.\ \method~8B: $50.92$/$52.25$).}}
  \label{tab:ablation}
\end{table}

\begin{table}[t]
  \centering
  \footnotesize
  \setlength{\tabcolsep}{4pt}
  \renewcommand{\arraystretch}{1.14}
  \begin{tabularx}{\columnwidth}{@{}Xccc@{}}
    \toprule
    \textbf{Model} & \makecell{\textbf{Single}\\(s/anim) $\downarrow$} & \makecell{\textbf{Per-Frame}\\(ms) $\downarrow$} & \makecell{\textbf{Batch}\\(anim/s) $\uparrow$} \\
    \midrule
    \method (8B, Ours) & \textbf{1.17} & \textbf{273} & \textbf{1.96} \\
    \bottomrule
  \end{tabularx}
  \caption{\textbf{\method~($8$B) speed on one RTX~3090 ($24$\,GB).} $3$-run medians ($44$ anim., $K{=}2$, ${\ge}\text{INT8}$; $B{=}1$/$32$).}
  \label{tab:speed}
\end{table}

\begin{figure}[t]
  \centering
  \includegraphics[width=0.92\columnwidth]{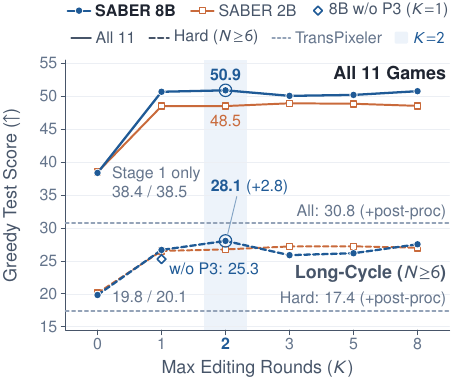}
  \caption{\textbf{Greedy test score vs.\ max editing rounds.} Solid: all test games; dashed: hard long-cycle games.}
  \label{fig:k_curve}
\end{figure}

\mypara{Ablation Analysis}
\Cref{tab:ablation} and \cref{fig:k_curve} yield three insights.
First, \textbf{decoupling local edits into a 2D pixel editor is essential}: removing \painter leaves rigid macro code unable to deform limbs or $1$-px outlines ($-12.54$/$-12.48$), while forcing the same $8$B VLM to emit pixel patches as text (\emph{Monolithic}) still trails by $-10.46$/$-10.45$.
Indeed, even our $2$B VLM paired with the $200$M \painter ($48.53$/$51.09$, \cref{tab:main_results}) beats the $4\times$ larger monolithic $8$B VLM ($40.46$/$41.80$) by $+8.07$/$+9.29$ points, confirming that 2D spatial modeling and discrete palette pointers matter far more than VLM size.
Second, removing \textbf{Phase~1 pretraining} causes a substantial $-3.99$/$-3.14$ drop (with edit-gate recall falling from $0.405$ to $0.319$ and frame $L_1$ worsening from $0.0428$ to $0.0475$): pretraining on $300\text{K}{+}$ augmented sprite-editing states teaches reusable $1$-px structural priors---continuous outlines, clean alpha edges, and palette-consistent shading---that Phases~2--3 assemble under VLM motion semantics on our $3{,}995$-animation dataset.
Third, \textbf{multi-round editing helps most on hard long-cycle sprites} (\cref{fig:k_curve}).
Simple short-cycle sprites already converge in one pass, so overall averages in \cref{tab:ablation} show little gain past a single round.
On harder long-cycle games ($N{\ge}6$), however, Phase~3 training and a second round lift $8$B by $+2.76$ points (up to $+5.63$ on \emph{Metal Slug}) and improve $2$B as well.

\mypara{Inference Efficiency}
With SmoothQuant ${\ge}\text{INT8}$ deployment (\cref{app:inference_accel}), \method~($8$B) runs on a single RTX~3090 in \textbf{1.17\,s/animation} ($18.8$\,GB; \textbf{1.96\,anim/s} at $B{=}32$, \cref{tab:speed})---\textbf{26$\times$--51$\times$} faster than commercial APIs ($30\text{--}60$\,s/animation)---while retaining $98.3\%$ of BF16 quality ($S_{\mathrm{anim}}{=}50.03$ vs.\ $50.92$).
$2$B runs \textbf{2.3$\times$ faster} ($0.51$\,s/anim., $13.1$\,GB, $4.78$\,anim/s; $49.52$ vs.\ $48.53$ BF16).

\section{Conclusion}
\label{sec:conclusion}

Frontier multimodal coding agents (such as Gemini~4~Neon) unlock a new way to supervise 2D pixel-art animation: by inspecting sprite sheets, writing Python block-editing scripts, and repairing them against ground truth, an agent factors animations into reusable macro code and localized pixel-edit labels.
With these labels, a compact VLM copies and mirrors blocks from bidirectional bisection neighbors, while a lightweight 2D editor (\painter) refines non-rigid pixels via a discrete palette pointer preserving exact palette colors and crisp alpha.
Separating macro code reuse from local pixel editing lets \method decisively beat fine-tuned diffusion models and larger monolithic VLMs while running locally on one consumer GPU in about a second per animation---dozens of times faster than commercial APIs---and delivering style-aligned, engine-ready assets for indie studios.

\section*{Limitations}

Our study focuses on two primary boundaries that suggest natural directions for future work.
First, our current corpus and evaluation center on compact 2D walking and running cycles.
Extending \method to a broader range of 2D game sprites---including non-cyclic actions (e.g., combat attacks, spell casting, hit reactions), larger high-resolution characters, and multi-part boss animations---remains an open avenue for future exploration.
Second, constrained by available academic compute, we evaluate compact $2$B and $8$B VLM backbones paired with a $200$M-parameter \painter editor; scaling either the Base VLM or \painter to substantially larger parameter counts is left to future work.

\section*{Ethical Considerations}

This work poses minimal ethical risk.
All sprites used for training and evaluation come from open-source games (\emph{Tuxemon}, \emph{Stendhal}, \emph{Solarus}) or legally purchased commercial titles and sprite packs used strictly for non-redistributed academic research; raw datasets are not redistributed, and only qualitative test frames are shown for review.
\method is designed as an artist-in-the-loop productivity tool that animates an artist-approved initial frame rather than replacing human art direction.

\bibliography{refs}

\begin{thebibliography}{41}
\providecommand{\natexlab}[1]{#1}

\bibitem[{Alonso and Patow(2026)}]{alonso2026directional}
Kenneth Alonso and Gustavo Patow. 2026.
\newblock \href {https://doi.org/10.48550/arXiv.2610.27253} {Neural controlled
  directional frame generation for sprite animation}.
\newblock \emph{arXiv preprint arXiv:2610.27253}.

\bibitem[{Anderson et~al.(2024)Anderson, Shah, and
  Kreminski}]{anderson2024homogenization}
Barrett~R. Anderson, Jash~Hemant Shah, and Max Kreminski. 2024.
\newblock \href {https://doi.org/10.1145/3635636.3656204} {Homogenization
  effects of large language models on human creative ideation}.
\newblock In \emph{Proceedings of the 16th Conference on Creativity \&
  Cognition (C\&C)}, pages 413--425. ACM.

\bibitem[{Bai et~al.(2025)Bai, Cai, Chen, Chen, Chen, Cheng, Deng, Ding, Gao,
  Ge, Ge, Guo, Huang, Huang, Huang, Hui, Jiang, Li, Li, Li, Li, Lin, Lin, Liu,
  Liu, Liu, Liu, Liu, Liu, Lu, Luo, Lv, Men, Meng, Ren, Ren, Song, Sun, Tang,
  Tu, Wan, Wang, Wang, Wang, Wang, Xie, Xu, Xu, Xu, Yang, Yang, Yang, Yang, Yu,
  Zhang, Zhang, Zhang, Zheng, Zhong, Zhou, Zhou, Zhou, Zhu, and
  Zhu}]{bai2025qwen3vl}
Shuai Bai, Yuxuan Cai, Ruizhe Chen, Keqin Chen, Xionghui Chen, Zesen Cheng,
  Lianghao Deng, Wei Ding, Chang Gao, Chunjiang Ge, Wenbin Ge, Zhifang Guo,
  Qidong Huang, Jie Huang, Fei Huang, Binyuan Hui, Shutong Jiang, Zhaohai Li,
  Mingsheng Li, and 45 others. 2025.
\newblock \href {https://doi.org/10.48550/arXiv.2511.21631} {{Qwen3-VL}
  technical report}.
\newblock \emph{arXiv preprint arXiv:2511.21631}.

\bibitem[{Bengio et~al.(2015)Bengio, Vinyals, Jaitly, and
  Shazeer}]{bengio2015scheduled}
Samy Bengio, Oriol Vinyals, Navdeep Jaitly, and Noam Shazeer. 2015.
\newblock \href
  {https://proceedings.neurips.cc/paper_files/paper/2015/hash/e995f98d56967d946471af29d7bf99f1-Abstract.html}
  {Scheduled sampling for sequence prediction with recurrent neural networks}.
\newblock In \emph{Advances in Neural Information Processing Systems
  (NeurIPS)}, volume~28, pages 1171--1179. Curran Associates, Inc.

\bibitem[{Binninger and Sorkine-Hornung(2024)}]{binninger2024sdpxl}
Alexandre Binninger and Olga Sorkine-Hornung. 2024.
\newblock \href {https://doi.org/10.1145/3680528.3687570} {{SD-$\pi$XL}:
  Generating low-resolution quantized imagery via score distillation}.
\newblock In \emph{SIGGRAPH Asia 2024 Conference Papers}, pages 17:1--17:12.
  ACM.

\bibitem[{Chang et~al.(2022)Chang, Zhang, Jiang, Liu, and
  Freeman}]{chang2022maskgit}
Huiwen Chang, Han Zhang, Lu~Jiang, Ce~Liu, and William~T. Freeman. 2022.
\newblock \href {https://doi.org/10.1109/CVPR52688.2022.01103} {{MaskGIT}:
  Masked generative image transformer}.
\newblock In \emph{Proceedings of the IEEE/CVF Conference on Computer Vision
  and Pattern Recognition (CVPR)}, pages 11315--11325. IEEE.

\bibitem[{Coutinho and Chaimowicz(2022)}]{coutinho2022sprites}
Fl{\'a}vio Coutinho and Luiz Chaimowicz. 2022.
\newblock \href {https://doi.org/10.1609/aiide.v18i1.21951} {On the challenges
  of generating pixel art character sprites using {GANs}}.
\newblock In \emph{Proceedings of the AAAI Conference on Artificial
  Intelligence and Interactive Digital Entertainment (AIIDE)}, volume~18, pages
  87--94. AAAI Press.

\bibitem[{Coutinho and Chaimowicz(2024)}]{coutinho2024imputation}
Fl{\'a}vio Coutinho and Luiz Chaimowicz. 2024.
\newblock \href {https://doi.org/10.5753/sbgames.2024.241116} {A missing data
  imputation {GAN} for character sprite generation}.
\newblock In \emph{Proceedings of the Brazilian Symposium on Games and Digital
  Entertainment (SBGames)}, pages 436--455. Sociedade Brasileira de
  Computa{\c{c}}{\~a}o.

\bibitem[{Doshi and Hauser(2024)}]{doshi2024generative}
Anil~R. Doshi and Oliver~P. Hauser. 2024.
\newblock \href {https://doi.org/10.1126/sciadv.adn5290} {Generative {AI}
  enhances individual creativity but reduces the collective diversity of novel
  content}.
\newblock \emph{Science Advances}, 10(28):eadn5290.

\bibitem[{Fang et~al.(2024)Fang, Sun, Wang, Huang, Wang, and
  Cao}]{fang2024eva02}
Yuxin Fang, Quan Sun, Xinggang Wang, Tiejun Huang, Xinlong Wang, and Yue Cao.
  2024.
\newblock \href {https://doi.org/10.1016/j.imavis.2024.105171} {{EVA-02}: A
  visual representation for neon genesis}.
\newblock \emph{Image and Vision Computing}, 149:105171.

\bibitem[{Fu et~al.(2023)Fu, Tamir, Sundaram, Chai, Zhang, Dekel, and
  Isola}]{fu2023dreamsim}
Stephanie Fu, Netanel Tamir, Shobhita Sundaram, Lucy Chai, Richard Zhang, Tali
  Dekel, and Phillip Isola. 2023.
\newblock \href {https://doi.org/10.52202/075280-2208} {{DreamSim}: Learning
  new dimensions of human visual similarity using synthetic data}.
\newblock In \emph{Advances in Neural Information Processing Systems
  (NeurIPS)}, volume~36, pages 50742--50768. Curran Associates, Inc.

\bibitem[{Gerstner et~al.(2012)Gerstner, DeCarlo, Alexa, Finkelstein, Gingold,
  and Nealen}]{gerstner2012pixelated}
Timothy Gerstner, Doug DeCarlo, Marc Alexa, Adam Finkelstein, Yotam Gingold,
  and Andrew Nealen. 2012.
\newblock \href {https://doi.org/10.2312/PE/NPAR/NPAR12/029-036} {Pixelated
  image abstraction}.
\newblock In \emph{Proceedings of the Symposium on Non-Photorealistic Animation
  and Rendering (NPAR)}, pages 29--36. Eurographics Association.

\bibitem[{Gimbert(2026)}]{gimbert2026spritetomesh}
Bastien Gimbert. 2026.
\newblock \href {https://doi.org/10.48550/arXiv.2602.21153} {{SPRITETOMESH}:
  Automatic mesh generation for {2D} skeletal animation using learned
  segmentation and contour-aware vertex placement}.
\newblock \emph{arXiv preprint arXiv:2602.21153}.

\bibitem[{Han et~al.(2018)Han, Wen, He, Zhu, Tan, Han, and
  Wong}]{han2018pixelization}
Chu Han, Qiang Wen, Shengfeng He, Qianshu Zhu, Yinjie Tan, Guoqiang Han, and
  Tien-Tsin Wong. 2018.
\newblock \href {https://doi.org/10.1145/3272127.3275082} {Deep unsupervised
  pixelization}.
\newblock \emph{ACM Transactions on Graphics (TOG)}, 37(6):243:1--243:11.

\bibitem[{Hsieh et~al.(2024)Hsieh, Zhang, and Yan}]{spritesheetdiffusion2024}
Cheng-An Hsieh, Jing Zhang, and Ava Yan. 2024.
\newblock \href {https://doi.org/10.48550/arXiv.2412.03685} {Sprite sheet
  diffusion: Generate game character for animation}.
\newblock \emph{arXiv preprint arXiv:2412.03685}.

\bibitem[{Hu et~al.(2022)Hu, Shen, Wallis, Allen-Zhu, Li, Wang, Wang, and
  Chen}]{hu2022lora}
Edward~J. Hu, Yelong Shen, Phillip Wallis, Zeyuan Allen-Zhu, Yuanzhi Li, Shean
  Wang, Lu~Wang, and Weizhu Chen. 2022.
\newblock \href {https://openreview.net/forum?id=nZeVKeeFYf9} {{LoRA}: Low-rank
  adaptation of large language models}.
\newblock In \emph{International Conference on Learning Representations
  (ICLR)}.

\bibitem[{Huang et~al.(2024)Huang, He, Yu, Zhang, Si, Jiang, Zhang, Wu, Jin,
  Chanpaisit, Wang, Chen, Wang, Lin, Qiao, and Liu}]{huang2024vbench}
Ziqi Huang, Yinan He, Jiashuo Yu, Fan Zhang, Chenyang Si, Yuming Jiang, Yuanhan
  Zhang, Tianxing Wu, Qingyang Jin, Nattapol Chanpaisit, Yaohui Wang, Xinyuan
  Chen, Limin Wang, Dahua Lin, Yu~Qiao, and Ziwei Liu. 2024.
\newblock \href {https://doi.org/10.1109/CVPR52733.2024.02060} {{VBench}:
  Comprehensive benchmark suite for video generative models}.
\newblock In \emph{Proceedings of the IEEE/CVF Conference on Computer Vision
  and Pattern Recognition (CVPR)}, pages 21807--21818. IEEE.

\bibitem[{Ju et~al.(2024)Ju, Zeng, Bian, Liu, and Xu}]{ju2024pnp}
Xuan Ju, Ailing Zeng, Yuxuan Bian, Shaoteng Liu, and Qiang Xu. 2024.
\newblock \href
  {https://proceedings.iclr.cc/paper_files/paper/2024/hash/661caac7729aa7d8c6b8ac0d39ccbc6a-Abstract-Conference.html}
  {{PnP} inversion: Boosting diffusion-based editing with 3 lines of code}.
\newblock In \emph{International Conference on Learning Representations
  (ICLR)}, pages 23395--23422.

\bibitem[{Lee et~al.(2019)Lee, Lee, Kim, Kosiorek, Choi, and Teh}]{lee2019set}
Juho Lee, Yoonho Lee, Jungtaek Kim, Adam Kosiorek, Seungjin Choi, and Yee~Whye
  Teh. 2019.
\newblock \href {https://proceedings.mlr.press/v97/lee19d.html} {Set
  transformer: A framework for attention-based permutation-invariant neural
  networks}.
\newblock In \emph{International Conference on Machine Learning (ICML)},
  volume~97 of \emph{Proceedings of Machine Learning Research}, pages
  3744--3753. PMLR.

\bibitem[{Liu et~al.(2025)Liu, Xu, Wang, Tan, Xu, Wang, Su, and
  Shi}]{liu2025riganything}
Isabella Liu, Zhan Xu, Yifan Wang, Hao Tan, Zexiang Xu, Xiaolong Wang, Hao Su,
  and Zifan Shi. 2025.
\newblock \href {https://doi.org/10.1145/3731149} {{RigAnything}: Template-free
  autoregressive rigging for diverse {3D} assets}.
\newblock \emph{ACM Transactions on Graphics (TOG)}, 44(4):122:1--122:12.

\bibitem[{Liu et~al.(2024)Liu, Cun, Liu, Wang, Zhang, Chen, Liu, Zeng, Chan,
  and Shan}]{liu2024evalcrafter}
Yaofang Liu, Xiaodong Cun, Xuebo Liu, Xintao Wang, Yong Zhang, Haoxin Chen,
  Yang Liu, Tieyong Zeng, Raymond Chan, and Ying Shan. 2024.
\newblock \href {https://doi.org/10.1109/CVPR52733.2024.02090} {{EvalCrafter}:
  Benchmarking and evaluating large video generation models}.
\newblock In \emph{Proceedings of the IEEE/CVF Conference on Computer Vision
  and Pattern Recognition (CVPR)}, pages 22139--22149. IEEE.

\bibitem[{Madaan et~al.(2023)Madaan, Tandon, Gupta, Hallinan, Gao, Wiegreffe,
  Alon, Dziri, Prabhumoye, Yang, Gupta, Majumder, Hermann, Welleck,
  Yazdanbakhsh, and Clark}]{madaan2023selfrefine}
Aman Madaan, Niket Tandon, Prakhar Gupta, Skyler Hallinan, Luyu Gao, Sarah
  Wiegreffe, Uri Alon, Nouha Dziri, Shrimai Prabhumoye, Yiming Yang, Shashank
  Gupta, Bodhisattwa~Prasad Majumder, Katherine Hermann, Sean Welleck, Amir
  Yazdanbakhsh, and Peter Clark. 2023.
\newblock \href {https://doi.org/10.52202/075280-2019} {{Self-Refine}:
  Iterative refinement with self-feedback}.
\newblock In \emph{Advances in Neural Information Processing Systems
  (NeurIPS)}, volume~36, pages 46534--46594. Curran Associates, Inc.

\bibitem[{Oquab et~al.(2024)Oquab, Darcet, Moutakanni, Vo, Szafraniec,
  Khalidov, Fernandez, Haziza, Massa, El-Nouby, Assran, Ballas, Galuba, Howes,
  Huang, Li, Misra, Rabbat, Sharma, Synnaeve, Xu, J{\'e}gou, Mairal, Labatut,
  Joulin, and Bojanowski}]{oquab2024dinov2}
Maxime Oquab, Timoth{\'e}e Darcet, Th{\'e}o Moutakanni, Huy~V. Vo, Marc
  Szafraniec, Vasil Khalidov, Pierre Fernandez, Daniel Haziza, Francisco Massa,
  Alaaeldin El-Nouby, Mahmoud Assran, Nicolas Ballas, Wojciech Galuba, Russell
  Howes, Po-Yao Huang, Shang-Wen Li, Ishan Misra, Michael Rabbat, Vasu Sharma,
  and 7 others. 2024.
\newblock \href {https://openreview.net/forum?id=a68SUt6zFt} {{DINOv2}:
  Learning robust visual features without supervision}.
\newblock \emph{Transactions on Machine Learning Research (TMLR)}.

\bibitem[{Padmakumar and He(2024)}]{padmakumar2024diversity}
Vishakh Padmakumar and He~He. 2024.
\newblock \href
  {https://proceedings.iclr.cc/paper_files/paper/2024/hash/02dec8877fb7c6aa9a79f81661baca7c-Abstract-Conference.html}
  {Does writing with language models reduce content diversity?}
\newblock In \emph{International Conference on Learning Representations
  (ICLR)}, pages 642--669.

\bibitem[{Peebles and Xie(2023)}]{peebles2023dit}
William Peebles and Saining Xie. 2023.
\newblock \href {https://doi.org/10.1109/ICCV51070.2023.00387} {Scalable
  diffusion models with transformers}.
\newblock In \emph{Proceedings of the IEEE/CVF International Conference on
  Computer Vision (ICCV)}, pages 4195--4205. IEEE.

\bibitem[{Poursaeed et~al.(2020)Poursaeed, Kim, Shechtman, Saito, and
  Belongie}]{poursaeed2020neuralpuppet}
Omid Poursaeed, Vladimir~G. Kim, Eli Shechtman, Jun Saito, and Serge Belongie.
  2020.
\newblock \href {https://doi.org/10.1109/WACV45572.2020.9093346} {{Neural
  Puppet}: Generative layered cartoon characters}.
\newblock In \emph{Proceedings of the IEEE/CVF Winter Conference on
  Applications of Computer Vision (WACV)}, pages 3335--3345. IEEE.

\bibitem[{Ruiz et~al.(2023)Ruiz, Li, Jampani, Pritch, Rubinstein, and
  Aberman}]{ruiz2023dreambooth}
Nataniel Ruiz, Yuanzhen Li, Varun Jampani, Yael Pritch, Michael Rubinstein, and
  Kfir Aberman. 2023.
\newblock \href {https://doi.org/10.1109/CVPR52729.2023.02155} {{DreamBooth}:
  Fine tuning text-to-image diffusion models for subject-driven generation}.
\newblock In \emph{Proceedings of the IEEE/CVF Conference on Computer Vision
  and Pattern Recognition (CVPR)}, pages 22500--22510. IEEE.

\bibitem[{Silber(2015)}]{silber2015pixelart}
Daniel Silber. 2015.
\newblock \href {https://doi.org/10.1201/b18786} {\emph{Pixel Art for Game
  Developers}}.
\newblock CRC Press.

\bibitem[{Smith et~al.(2023)Smith, Zheng, Li, Jain, and
  Hodgins}]{smith2023animated}
Harrison~Jesse Smith, Qingyuan Zheng, Yifei Li, Somya Jain, and Jessica~K.
  Hodgins. 2023.
\newblock \href {https://doi.org/10.1145/3592788} {A method for animating
  children's drawings of the human figure}.
\newblock \emph{ACM Transactions on Graphics (TOG)}, 42(3):32:1--32:15.

\bibitem[{Sohn et~al.(2023)Sohn, Jiang, Barber, Lee, Ruiz, Krishnan, Chang, Li,
  Essa, Rubinstein, Hao, Entis, Blok, and Castro~Chin}]{sohn2023styledrop}
Kihyuk Sohn, Lu~Jiang, Jarred Barber, Kimin Lee, Nataniel Ruiz, Dilip Krishnan,
  Huiwen Chang, Yuanzhen Li, Irfan~A. Essa, Michael Rubinstein, Yuan Hao, Glenn
  Entis, Irina Blok, and Daniel Castro~Chin. 2023.
\newblock \href {https://doi.org/10.52202/075280-2920} {{StyleDrop}:
  Text-to-image synthesis of any style}.
\newblock In \emph{Advances in Neural Information Processing Systems
  (NeurIPS)}, volume~36, pages 66860--66889. Curran Associates, Inc.

\bibitem[{Song et~al.(2025{\natexlab{a}})Song, Li, Yang, Xu, Wei, Liu, Feng,
  Lin, and Zhang}]{song2025puppeteer}
Chaoyue Song, Xiu Li, Fan Yang, Zhongcong Xu, Jiacheng Wei, Fayao Liu, Jiashi
  Feng, Guosheng Lin, and Jianfeng Zhang. 2025{\natexlab{a}}.
\newblock \href {https://doi.org/10.52202/085713-2422} {{Puppeteer}: Rig and
  animate your {3D} models}.
\newblock In \emph{Advances in Neural Information Processing Systems
  (NeurIPS)}, volume~38, pages 72152--72184. Curran Associates, Inc.

\bibitem[{Song et~al.(2025{\natexlab{b}})Song, Zhang, Eisenach, Kakade, Foster,
  and Ghai}]{song2025mindthegap}
Yuda Song, Hanlin Zhang, Carson Eisenach, Sham Kakade, Dean Foster, and Udaya
  Ghai. 2025{\natexlab{b}}.
\newblock \href
  {https://proceedings.iclr.cc/paper_files/paper/2025/hash/63943ee9fe347f3d95892cf87d9a42e6-Abstract-Conference.html}
  {Mind the gap: Examining the self-improvement capabilities of large language
  models}.
\newblock In \emph{International Conference on Learning Representations
  (ICLR)}, pages 39894--39931.

\bibitem[{Su et~al.(2024)Su, Ahmed, Lu, Pan, Bo, and Liu}]{su2024roformer}
Jianlin Su, Murtadha Ahmed, Yu~Lu, Shengfeng Pan, Wen Bo, and Yunfeng Liu.
  2024.
\newblock \href {https://doi.org/10.1016/j.neucom.2023.127063} {{RoFormer}:
  Enhanced transformer with rotary position embedding}.
\newblock \emph{Neurocomputing}, 568:127063.

\bibitem[{Wang et~al.(2025)Wang, Li, Chen, Wang, Zhang, Zhang, Lin, and
  Chen}]{wang2025transpixeler}
Luozhou Wang, Yijun Li, Zhifei Chen, Jui-Hsien Wang, Zhifei Zhang, He~Zhang,
  Zhe Lin, and Ying-Cong Chen. 2025.
\newblock \href {https://doi.org/10.1109/CVPR52734.2025.01699} {{TransPixeler}:
  Advancing text-to-video generation with transparency}.
\newblock In \emph{Proceedings of the IEEE/CVF Conference on Computer Vision
  and Pattern Recognition (CVPR)}, pages 18229--18239. IEEE.

\bibitem[{Williams(2009)}]{williams2009animators}
Richard~E. Williams. 2009.
\newblock \emph{The Animator's Survival Kit}, expanded edition.
\newblock Faber \& Faber, London.

\bibitem[{Wu et~al.(2026)Wu, Wang, Zheng, Yan, Xiao, Luo, Wang, Li, Jiang, Liu,
  Zhou, Xia, Liu, Li, Deng, Luo, Zhang, Zhang, Liu, Lian, Wang, Wang, Huang,
  and Liu}]{wu2025omnigen2}
Chenyuan Wu, Jiahao Wang, Pengfei Zheng, Ruiran Yan, Shitao Xiao, Xin Luo,
  Yueze Wang, Wanli Li, Xiyan Jiang, Yexin Liu, Junjie Zhou, Ziyi Xia, Ze~Liu,
  Chaofan Li, Haoge Deng, Kun Luo, Bo~Zhang, Jiajun Zhang, Dong Liu, and 5
  others. 2026.
\newblock \href {https://doi.org/10.1109/CVPR54509.2026.02049} {{OmniGen2}:
  Towards instruction-aligned multimodal generation}.
\newblock In \emph{Proceedings of the IEEE/CVF Conference on Computer Vision
  and Pattern Recognition (CVPR)}, pages 21964--21975. IEEE.

\bibitem[{Wu et~al.(2025)Wu, Su, Ma, and Liao}]{wu2025aniclipart}
Ronghuan Wu, Wanchao Su, Kede Ma, and Jing Liao. 2025.
\newblock \href {https://doi.org/10.1007/s11263-024-02306-1} {{AniClipart}:
  Clipart animation with text-to-video priors}.
\newblock \emph{International Journal of Computer Vision (IJCV)},
  133(6):3149--3165.

\bibitem[{Wu et~al.(2022)Wu, Chai, Zhao, Deng, Liu, Wen, Wang, and
  He}]{wu2022sprites}
Zongwei Wu, Liangyu Chai, Nanxuan Zhao, Bailin Deng, Yongtuo Liu, Qiang Wen,
  Junle Wang, and Shengfeng He. 2022.
\newblock \href {https://doi.org/10.1145/3550454.3555482} {Make your own
  sprites: Aliasing-aware and cell-controllable pixelization}.
\newblock \emph{ACM Transactions on Graphics (TOG)}, 41(6):193:1--193:16.

\bibitem[{Yang et~al.(2025)Yang, Teng, Zheng, Ding, Huang, Xu, Yang, Hong,
  Zhang, Feng, Yin, Zhang, Wang, Cheng, Xu, Gu, Dong, and
  Tang}]{yang2024cogvideox}
Zhuoyi Yang, Jiayan Teng, Wendi Zheng, Ming Ding, Shiyu Huang, Jiazheng Xu,
  Yuanming Yang, Wenyi Hong, Xiaohan Zhang, Guanyu Feng, Da~Yin, Yuxuan Zhang,
  Weihan Wang, Yean Cheng, Bin Xu, Xiaotao Gu, Yuxiao Dong, and Jie Tang. 2025.
\newblock \href
  {https://proceedings.iclr.cc/paper_files/paper/2025/hash/ce31378e9f41d8907e97dab172b6c559-Abstract-Conference.html}
  {{CogVideoX}: Text-to-video diffusion models with an expert transformer}.
\newblock In \emph{International Conference on Learning Representations
  (ICLR)}, pages 83048--83077.

\bibitem[{Zhang et~al.(2026)Zhang, Liu, Tian, Li, Duan, and
  Liu}]{zhang2026pixelbench}
Haoquan Zhang, Feiyang Liu, Juanxi Tian, Wanhua Li, Haodong Duan, and Weiyang
  Liu. 2026.
\newblock \href {https://doi.org/10.48550/arXiv.2611.02540} {{PixelBench}: Can
  {LLMs} understand and generate images pixel by pixel?}
\newblock \emph{arXiv preprint arXiv:2611.02540}.

\bibitem[{Zhang et~al.(2018)Zhang, Isola, Efros, Shechtman, and
  Wang}]{zhang2018lpips}
Richard Zhang, Phillip Isola, Alexei~A. Efros, Eli Shechtman, and Oliver Wang.
  2018.
\newblock \href {https://doi.org/10.1109/CVPR.2018.00068} {The unreasonable
  effectiveness of deep features as a perceptual metric}.
\newblock In \emph{Proceedings of the IEEE/CVF Conference on Computer Vision
  and Pattern Recognition (CVPR)}, pages 586--595. IEEE.

\end{thebibliography}

\clearpage
\appendix
\raggedbottom
\section{Dataset and Worked Example}
\label[appendix]{app:script_example}

\subsection{Corpus, Standardization, and Splits}
We collect $4{,}115$ single-direction walking and running animations ($19{,}178$ frames, $N \in [2, 12]$) across $11$ pixel-art games and apply five standardization steps for a uniform format:
\begin{enumerate}[leftmargin=1.3em, itemsep=1pt, parsep=0pt, topsep=2pt]
  \item \textbf{Compact canvas ($W \le 64,\ H \le 66$):} multi-directional sprite sheets are split into single-direction animations and filtered to compact frames of at most $64{\times}66$\,px.
  \item \textbf{Shared tight foreground bounding box:} we find the smallest rectangle enclosing all non-transparent pixels across all $N$ frames and crop every frame to that shared box---trimming empty borders while preserving frame-to-frame alignment (e.g., $1$-px bobbing).
  \item \textbf{Hard alpha and zeroed transparent RGB:} on the $9$ crisp pixel-art sources, stray semi-transparent edge pixels are binarized to $A \in \{0, 255\}$ (\emph{Stardew Valley} and \emph{Infectonator~HC} keep their intentional soft ground shadows). Across all $4{,}115$ animations, every transparent pixel ($A{=}0$) is set to $(0, 0, 0, 0)$ so invisible RGB noise never enters palettes or pixel losses.
  \item \textbf{Discrete palette bound ($|\cP| \le 128$):} each animation uses at most $128$ distinct RGBA colors.
  \item \textbf{Minimal single cycle:} any raw animation repeating an identical sub-sequence verbatim (e.g., an $8$-frame strip duplicating a $4$-frame loop twice) is trimmed to its shortest period $N$.
\end{enumerate}

\noindent\textbf{Character-Disjoint Splits.}
To ensure the same character never appears in more than one split, we group all animations of the same character (across all facing directions and actions) together and cross-check cropped foreground pixel hashes (\codesm{crop\_hash}) across splits to catch visually identical characters under different asset names.
This partitions all $1{,}202$ distinct characters into strictly non-overlapping splits---train ($3{,}995$ animations, $1{,}151$ characters), validation ($76$ animations, $31$ characters), and test ($44$ animations, $20$ characters)---so no validation or test character is seen in training.

\subsection{Motion Prompt Annotation}
For each standardized animation, we place all frames side by side into one enlarged image (scaled without blurring so every pixel stays sharp) and prompt Gemini~4~Neon to write a concise Chinese motion prompt $\ctxt$ covering visible appearance, facing direction, and frame-to-frame motion cues (limb alternation, vertical bobbing, cloth/hair sway, and gait rhythm).
Because low-resolution pixel sprites are easy to misread in a single pass---single-pass captions can confuse facing direction, attire colors, or subtle $1$-px movements, which would corrupt text-conditioned motion training---an independent second pass of Gemini~4~Neon uniformly audits and refines each draft prompt against the multi-frame image for direction, visual faithfulness, and gait accuracy.

\subsection{Code-Label Generation}
To turn raw sprite sheets into training labels for both stages, we process each animation $I_{0:N-1}$ along recursive bisection order $\pi$ (\cref{sec:overview}).
At target frame $t$, our label-generation pipeline (built with Gemini~4~Neon) inspects $I_t$ alongside the $5$-frame ground-truth reference window $\cW_t^{\mathrm{gt}} = (I_0, I_{p_1}, I_{p_2}, I_{n_1}, I_{n_2})$ and writes a short Python macro script using a small, fixed sprite-editing library (\codesm{animlib}; core helpers in \cref{lst:knight_script}).
The library provides deterministic pixel-grid operations---copying and shifting frames, copying or mirroring rectangular blocks, moving or rotating rigid parts, remapping colors, and filling or clearing boxes---so scripts maximize rigid reuse from earlier frames without encoding raw pixels in code.
Every script is run against $I_t$ and iteratively verified for exact pixel alignment and valid palette coverage.

Each verified script directly defines both Stage~1 and Stage~2 training targets.
If the macro operations alone already reproduce $I_t$ with $0$ pixel error ($26.5\%$ of target frames), the script returns the finished frame directly as a Stage~1 target and Stage~2 is skipped.
Otherwise, macro operations leave localized non-rigid differences: the script ends with \codesm{return paint(c)}\painttok to hand off to Stage~2, and if $I_t$ contains colors absent from $I_0$, those extra colors $\cP_t^{\mathrm{extra}}$ are listed at the top of the script so Stage~2's palette covers $I_t$.
Executing this script yields coarse draft $\Imac$, and the pair $(\Imac, I_t)$ supervises Stage~2 \painter.

\subsection{Worked Example}
\begin{figure*}[p]
  \centering
  \includegraphics[width=0.98\textwidth]{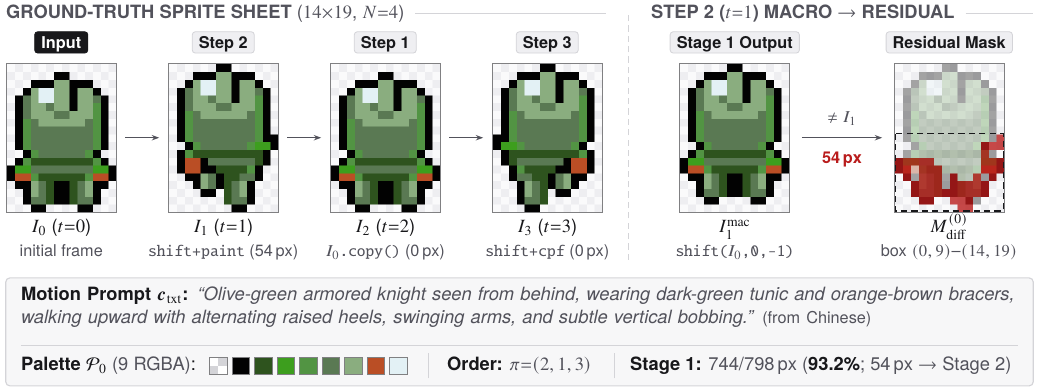}
  \caption{\textbf{Worked dataset example ($14{\times}19$, $N{=}4$, bisection order $\pi{=}(2,1,3)$).} Frames and Step~2 residual.}
  \label{fig:app_example}

  \vspace{8pt}
  \begin{minipage}{\textwidth}
\begin{lstlisting}[caption={Self-contained helpers and per-frame Stage~1 scripts matching \cref{fig:app_example} along $\pi = (2, 1, 3)$.}, label={lst:knight_script}]
# === Self-contained animlib helpers (used in Fig. 1 and this animation) ===
from PIL import Image
def step_pixel(fn): return fn  # marks a per-frame entry point build_frame(I_list)
def shift(img, dx, dy):        # integer (dx, dy) translation onto a transparent canvas
    out = Image.new("RGBA", img.size, (0, 0, 0, 0))
    out.paste(img, (dx, dy))
    return out
def cpf(dst, src, x0, y0, x1, y1, dx, dy):  # crop box from src, flip left-right, paste
    dst.paste(src.crop((x0, y0, x1, y1)).transpose(Image.Transpose.FLIP_LEFT_RIGHT), (dx, dy))
def paint(c):                  # returns coarse draft I_t^mac for Stage 2
    return c

# === Per-frame Stage 1 scripts (I_0 is input; I_list = [I_0, I_p1, I_p2, I_n1, I_n2]) ===

# [Step 1 -> Frame I_2 (t=2)]  I_list=[I_0, -, -, I_0, -] | 0 residual px (skip Stage 2)
# size: 14x19
from animlib import step_pixel
@step_pixel
def build_frame(I_list):
    return I_list[0].copy()

# [Step 2 -> Frame I_1 (t=1)]  I_list=[I_0, -, -, I_2, -] | 54 residual px -> PixelPainter
# size: 14x19
from animlib import step_pixel, shift, paint
@step_pixel
def build_frame(I_list):
    c = shift(I_list[0], 0, -1)            # shift I_0 up by 1 px -> coarse draft I_1^mac
    return paint(c)<|paint|>               # returns I_1^mac; <|paint|> invokes Stage 2

# [Step 3 -> Frame I_3 (t=3)]  I_list=[I_0, I_2, I_1, I_0, -] | 0 residual px (skip Stage 2)
# size: 14x19
from animlib import step_pixel, shift, cpf
@step_pixel
def build_frame(I_list):
    c = shift(I_list[0], 0, -1)            # shift I_0 up by 1 px (same vertical bob)
    cpf(c, I_list[2], 0, 9, 14, 19, 0, 9)  # crop & h-flip lower half from I_list[2]=I_1
    return c
\end{lstlisting}
  \end{minipage}
\end{figure*}

\Cref{fig:app_example} and \cref{lst:knight_script} show the per-frame Stage~1 scripts on a real $14{\times}19$, $N{=}4$ animation along recursive bisection order $\pi = (2, 1, 3)$ (\cref{sec:overview}), matching frames $I_2, I_1, I_3$ one-to-one: zero-residual copy ($I_2$), \codesm{shift}+\codesm{paint} handoff for $54$ residual pixels ($I_1$), and opposite-stride flip ($I_3$).

\clearpage
\section{\painter Inputs and 3D RoPE}
\label[appendix]{app:painter_inputs}

This appendix collects the complete notation reference for \method (\cref{tab:notation}) and the implementation details deferred from \cref{sec:stage2_painter} for \palenc, Module~\textbf{A}'s $12$-channel pixel input tensor, and Module~\textbf{C}'s 3D RoPE.

\begin{table*}[t]
\centering
\small
\setlength{\tabcolsep}{6pt}
\renewcommand{\arraystretch}{1.24}
\begin{tabularx}{\textwidth}{@{}l>{\raggedright\arraybackslash}X@{}}
\toprule
\textbf{Symbol} & \textbf{Meaning} \\
\midrule
\multicolumn{2}{@{}l}{\textit{Task Inputs, Frames, and Palettes}} \\
$I_0,\, I_t,\, \hat{I}_t$ & Initial input RGBA frame, ground-truth target frame $t$, and generated frame $t$ ($\in \{0,\dots,255\}^{H \times W \times 4}$) \\
$I_{0:N-1}$ & Complete ground-truth $N$-frame animation $(I_0, I_1, \dots, I_{N-1})$ \\
$\ctxt$ & Text motion prompt describing character appearance, facing direction, and movement \\
$N$ & Target animation length (number of frames in one minimal animation cycle) \\
$\cP_0,\, \cP$ & Initial RGBA palette of $I_0$ and full animation palette ($\cP_0 \subseteq \cP$) \\
$\cP_t^{\mathrm{extra}}$ & Extra RGBA colors needed at frame $t$ that are absent from $I_0$ (predicted by Stage~1) \\
$\cP_t$ & Active union palette at frame $t$: transparent $(0,0,0,0)$ at slot~$0$, plus colors from $I_0, \cW_t, \Imac, \cP_t^{\mathrm{extra}}$ \\
\midrule
\multicolumn{2}{@{}l}{\textit{Outer Coarse-to-Fine Frame Scheduler}} \\
$\pi$ & Recursive bisection frame order (midpoint keyframe first, then split intervals; e.g., $(2,1,3)$ for $N{=}4$) \\
$\cG$ & Index set of frames already generated so far (initialized to $\{0\}$) \\
$\cW_t$ & Fixed $5$-frame window $(I_0, \hat{I}_{p_1}, \hat{I}_{p_2}, \hat{I}_{n_1}, \hat{I}_{n_2})$: $I_0$ plus up to $2$ nearest past and $2$ nearest future frames \\
\midrule
\multicolumn{2}{@{}l}{\textit{Stage 1: Macro Code Editing (Base VLM)}} \\
$f_\theta$ & Base VLM ($8$B or $2$B) taking $(\cW_t, \ctxt, t, N)$ to autoregressively generate macro script $S_t$ \\
$S_t$ & Per-frame executable Python macro script for frame $t$ (with optional $\cP_t^{\mathrm{extra}}$ header) \\
$\cE,\, \Imac$ & Deterministic script executor $\cE$ and resulting coarse draft $\Imac = \cE(S_t, \cW_t)$ \\
\painttok & Special token ending $S_t$ when local edits remain, stopping Stage~1 decoding to invoke Stage~2 \\
$\Evlm,\, \hpaint$ & Base VLM hidden states over $(\ctxt, S_t)$ and their final vector $\hpaint = \Evlm[-1]$ at \painttok \\
\midrule
\multicolumn{2}{@{}l}{\textit{Stage 2: Local Refinement} (\painter)} \\
$g_\phi$ & Lightweight 2D pixel editor (\painter, $200$M parameters) refining $\Imac$ strictly within $\cP_t$ \\
$K,\, \tau$ & Maximum editing rounds ($K{=}2$ default) and edit-gate probability threshold ($\tau{=}0.75$) \\
$Y^{(k)}$ & $H{\times}W$ palette-indexed canvas of color IDs in $\{0,\dots,|\cP_t|{-}1\}$ after round $k$ ($Y^{(0)}$ from $\Imac$) \\
$\Kpal,\, \Kpal^{\mathrm{enc}}$ & \palenc matching keys ($\R^{|\cP_t|\times 512}$) and input color embeddings ($\R^{|\cP_t|\times 192}$) \\
$Z_{\mathrm{cur}}^{1},\, Z_{\mathrm{cur}}^{1/2},\, Z_{\mathrm{cur}}^{1/4}$ & Multi-scale CNN features of current canvas $Y^{(k-1)}$ at $1{:}1$, $1/2$, and $1/4$ scales \\
$Z_{\mathrm{refs}}^{1/4}$ & Shared-encoder $1/4$-scale visual tokens of valid reference frames in $\cW_t$ \\
$\tilde{Z}_{\mathrm{cur}}^{1/4}$ & Transformer-refined $1/4$-scale current-frame tokens after joint self-attention with $\Evlm$ and $Z_{\mathrm{refs}}^{1/4}$ \\
$\gcond$ & Global AdaLN vector summing cycle-phase embedding $g_{\mathrm{phase}}(t/N)$ and VLM summary $g_{\mathrm{vlm}}(\hpaint)$ \\
$p_{\mathrm{edit}},\, \pcol$ & Per-pixel edit probability $p_{\mathrm{edit}}(u) \in [0,1]$ and discrete color distribution $\pcol(u) \in \Delta^{|\cP_t|-1}$ \\
\bottomrule
\end{tabularx}
\caption{\textbf{Summary of key notation used in \method.}}
\label{tab:notation}
\end{table*}

\subsection{Input Encoding Details}
To make \cref{sec:stage2_painter} fully reproducible, we specify the exact normalization formulas for \palenc ($g_{\mathrm{pal}}$) and the $12$-channel per-pixel input to the shared CNN encoder $g_{\mathrm{enc}}$ (Module~\textbf{A}).

\mypara{\palenc Descriptor Scaling}
In $g_{\mathrm{pal}}$ (\cref{fig:pal_enc}), each color's $12$-d descriptor $\mathbf{d}_j$ normalizes area coverage as $\mathrm{cnt}_j/(HW)$, foreground position as normalized centroid $(\bar{x}, \bar{y})$ and isotropic spread $\sigma$ within $I_0$'s foreground bounding box, and connected-component count as $\log(1 + N_{\mathrm{cc}})/5$.
A linear layer maps $\mathbf{d}_j$ to $d_{\mathrm{pal}}{=}512$ before the $4$-layer position-free Set Transformer outputs matching keys $\Kpal \in \R^{|\cP_t|\times 512}$ and projected input embeddings $\Kpal^{\mathrm{enc}} \in \R^{|\cP_t|\times 192}$.

\mypara{Per-Pixel $12$-Channel Encoder Input}
Module~\textbf{A} ($g_{\mathrm{enc}}$, channel widths $192, 384, 768$ at $1{:}1$, $1/2$, $1/4$ scales) encodes both the current canvas $Y^{(k-1)}$ and every valid reference frame in $\cW_t$ through one shared 2D CNN.
Let $C_{\mathrm{cur}}(u) = \cP_t[Y^{(k-1)}(u)] / 255$ denote the normalized RGBA color of the current draft at pixel $u$, and $C_r(u) = I_r(u) / 255$ that of reference frame $r \in \cW_t$.
Each frame is formatted into a unified $12$-channel $H{\times}W$ tensor (\cref{tab:app_12ch}), projected to $192$ channels, and summed pixel-wise with $\Kpal^{\mathrm{enc}}[Y(u)]$ (or a learned \codesm{[MASK]} vector during masked training).
Padded border pixels outside $H{\times}W$ and empty reference slots have all $12$ channels strictly zeroed.

\begin{table*}[t]
\centering
\small
\setlength{\tabcolsep}{5pt}
\renewcommand{\arraystretch}{1.22}
\begin{tabularx}{\textwidth}{@{}ccl>{\raggedright\arraybackslash}X@{}}
\toprule
\textbf{Ch.} & \textbf{Dim} & \textbf{Applies To} & \textbf{Definition and Masking Rule} \\
\midrule
\multicolumn{4}{@{}l}{\textit{Appearance and Training Mask}} \\
$0\text{--}3$ & $4$ & $Y^{(k-1)},\, \cW_t$ & Normalized RGBA color ($C_{\mathrm{cur}}(u)$ or $C_r(u) \in [0, 1]^4$); zeroed on \codesm{[MASK]} pixels \\
$4$ & $1$ & $Y^{(k-1)},\, \cW_t$ & Binary \codesm{[MASK]} flag ($1$ on masked pixels of $Y^{(k-1)}$ in training; $0$ elsewhere and at inference) \\
\midrule
\multicolumn{4}{@{}l}{\textit{Frame Type and Relative Timing}} \\
$5$ & $1$ & $Y^{(k-1)},\, \cW_t$ & Signed relative time offset $\Delta t = (t_r - t)/N$ ($0$ for current canvas $Y^{(k-1)}$) \\
$6\text{--}8$ & $3$ & $Y^{(k-1)},\, \cW_t$ & Binary frame-type flags $(\indicator_{\mathrm{cur}},\, \indicator_{I_0},\, \indicator_{\mathrm{fut}})$ for draft, initial frame $I_0$, and future references ($t_r > t$) \\
\midrule
\multicolumn{4}{@{}l}{\textit{$1{:}1$ Pixel Difference Hints (zeroed on masked pixels and all references)}} \\
$9$ & $1$ & $Y^{(k-1)}$ only & Nearest-reference RGBA $L_1$ distance $\min_{r \in \cW_t}\norm{C_{\mathrm{cur}}(u) - C_r(u)}_1 / 4$ \\
$10$ & $1$ & $Y^{(k-1)}$ only & Initial-frame $I_0$ RGBA $L_1$ distance $\norm{C_{\mathrm{cur}}(u) - C_0(u)}_1 / 4$ \\
$11$ & $1$ & $Y^{(k-1)}$ only & Foreground opacity flag $\indicator[\alpha > 0]$ on unmasked pixels of $Y^{(k-1)}$ \\
\bottomrule
\end{tabularx}
\caption{\textbf{Channel-by-channel breakdown of Module~\textbf{A}'s $12$-channel pixel input tensor ($g_{\mathrm{enc}}$).}}
\label{tab:app_12ch}
\end{table*}

\subsection{3D Rotary Position Embedding}
\begin{figure}[!htb]
  \centering
  \includegraphics[width=\columnwidth]{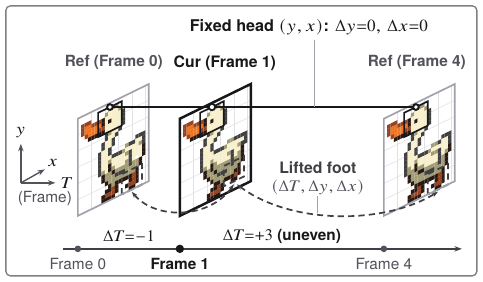}
  \caption{\textbf{3D RoPE over $(T, y, x)$ (frame $T$ matches \cref{fig:order}).} Attention uses exact relative gaps $(\Delta T, \Delta y, \Delta x)$.}
  \label{fig:3d_rope}
\end{figure}

Under recursive bisection, the reference frames in $\cW_t$ are not evenly spaced in time---for example, in \cref{fig:3d_rope}, Frame~$1$ looks back $1$ frame to Frame~$0$ ($\Delta T{=}{-}1$) and ahead $3$ frames to Frame~$4$ ($\Delta T{=}{+}3$).
We therefore assign every visual patch in Module~\textbf{C} its exact 3D coordinate $(T, y, x)$ (frame index $T$ and 2D patch location $y, x$).
With 3D RoPE, self-attention directly sees the exact gap $(\Delta T, \Delta y, \Delta x)$ between any two patches: unmoving parts stay aligned at the same $(y, x)$ (such as the head in \cref{fig:3d_rope}), while moving limbs track across uneven time gaps (e.g., the lifted foot).

Module~\textbf{C} is initialized from EVA-02-Base, whose $64$-d attention heads originally use 2D RoPE ($32$ dimensions for $y$ and $32$ for $x$).
To add frame time $T$ without disrupting pretrained spatial alignment, we keep the first $24$ dimensions of $y$ and $24$ of $x$ unchanged and allocate the remaining $16$ ($8$ from each axis) to $T$.
Because VLM text tokens $\Evlm$ carry no spatial or frame coordinates, we omit RoPE on $\Evlm$ so text tokens attend globally across every visual patch.

\section{Global AdaLN Conditioning}
\label[appendix]{app:adaln}

Both Module~\textbf{C} ($12$-layer Transformer) and Module~\textbf{D} ($2$-stage U-Net decoder) condition their blocks on the global vector $\gcond \in \R^{d}$ ($d{=}768$, \cref{eq:pp_cond}) via Adaptive LayerNorm (AdaLN).
Define the channel-wise affine modulation operator
\begin{equation}
  \mathrm{Mod}(\mathbf{u};\, \bm{\gamma}, \bm{\beta}) = \mathbf{u} \odot (\mathbf{1} + \bm{\gamma}) + \bm{\beta},
\end{equation}
where $\odot$ multiplies channel-wise (broadcast across all tokens or spatial positions).
In every conditioned block, a zero-initialized linear projection maps $\mathrm{SiLU}(\gcond)$ into modulation triplets $(\bm{\gamma}, \bm{\beta}, \bm{\alpha})$.
Using the residual gate $(\mathbf{1} + \bm{\alpha})$ instead of raw $\bm{\alpha}$ keeps the gate at $1$ rather than $0$ at initialization ($\bm{\gamma}{=}\bm{\beta}{=}\bm{\alpha}{=}\mathbf{0}$), so Module~\textbf{C} starts from intact pretrained EVA-02-Base weights.

\mypara{Transformer Bottleneck Blocks (Module~\textbf{C})}
Each layer $\ell \in \{1,\dots,12\}$ processes the packed valid token sequence $\mathbf{X} \in \R^{L_{\mathrm{seq}} \times d}$ (\cref{eq:pp_trans}) with two sub-layers---self-attention ($\mathrm{sa}$) and feed-forward ($\mathrm{ff}$)---so $\mathbf{W}_{\ell} \in \R^{6d \times d}$ predicts two separate triplets:
\begin{smallmath}%
\begin{equation}
  \begin{aligned}
    (&\bm{\gamma}_{\mathrm{sa}}, \bm{\beta}_{\mathrm{sa}}, \bm{\alpha}_{\mathrm{sa}}, \bm{\gamma}_{\mathrm{ff}}, \bm{\beta}_{\mathrm{ff}}, \bm{\alpha}_{\mathrm{ff}}) \\
    &= \mathrm{Split}_6\!\bigl(\mathbf{W}_{\ell}\,\mathrm{SiLU}(\gcond) + \mathbf{b}_{\ell}\bigr),
  \end{aligned}
\end{equation}%
\end{smallmath}%
applied to the two sub-layers independently:
\begin{smallmath}%
\begin{align}
  \mathbf{X}' &= \mathbf{X} + \mathrm{Attn}\!\bigl(\mathrm{Mod}(\mathrm{LN}_1(\mathbf{X});\, \bm{\gamma}_{\mathrm{sa}}, \bm{\beta}_{\mathrm{sa}})\bigr) \nonumber\\
              &\qquad \odot (\mathbf{1} + \bm{\alpha}_{\mathrm{sa}}), \\
  \mathbf{X}_{\mathrm{out}} &= \mathbf{X}' + \mathrm{FFN}\!\bigl(\mathrm{Mod}(\mathrm{LN}_2(\mathbf{X}');\, \bm{\gamma}_{\mathrm{ff}}, \bm{\beta}_{\mathrm{ff}})\bigr) \nonumber\\
              &\qquad \odot (\mathbf{1} + \bm{\alpha}_{\mathrm{ff}}).
\end{align}%
\end{smallmath}%
Separate triplets let $\mathrm{Attn}$ (cross-token lookup) and $\mathrm{FFN}$ (per-token updates) scale independently with cycle phase and prompt semantics.

\newpage
\mypara{U-Net Decoder Residual Blocks (Module~\textbf{D})}
Each 2D residual block operates on a feature map $\mathbf{F} \in \R^{C \times H' \times W'}$ with binary valid-canvas mask $\mathbf{V} \in \{0,1\}^{H' \times W'}$ ($0$ on padded borders).
Because each block has a single convolutional branch, $\mathbf{W}_{\mathrm{dec}} \in \R^{3C \times d}$ predicts one triplet $(\bm{\gamma}, \bm{\beta}, \bm{\alpha}) = \mathrm{Split}_3(\mathbf{W}_{\mathrm{dec}}\,\mathrm{SiLU}(\gcond) + \mathbf{b}_{\mathrm{dec}})$:
\begin{smallmath}%
\begin{align}
  \mathbf{H}_1 &= \mathrm{Conv}_{3\times 3}\!\bigl(\mathrm{SiLU}(\mathrm{Mod}(\mathrm{MGN}_1(\mathbf{F});\, \bm{\gamma}, \bm{\beta})) \odot \mathbf{V}\bigr) \nonumber\\
               &\qquad \odot \mathbf{V}, \\
  \mathbf{H}_2 &= \mathrm{Conv}_{3\times 3}\!\bigl(\mathrm{SiLU}(\mathrm{MGN}_2(\mathbf{H}_1)) \odot \mathbf{V}\bigr) \odot \mathbf{V}, \\
  \mathbf{F}_{\mathrm{out}} &= \bigl(\mathbf{F} + \mathbf{H}_2 \odot (\mathbf{1} + \bm{\alpha})\bigr) \odot \mathbf{V},
\end{align}%
\end{smallmath}%
where $\mathrm{MGN}$ is MaskedGroupNorm computed strictly over valid pixels $\mathbf{V}$ so zero-padded borders do not skew normalization statistics (the encoder $g_{\mathrm{enc}}$ uses unconditioned $\mathrm{MGN}$ only).

\section{Outer Generation Loop}
\label[appendix]{app:multiround_exact}

\Cref{alg:overview} gives the pseudocode for the two-stage outer frame loop described in \cref{sec:overview}.

\begin{algorithm}[ht!]
\caption{Coarse-to-Fine Frame Generation}
\label{alg:overview}
\footnotesize
\renewcommand{\arraystretch}{1.12}
\begin{algorithmic}[1]
  \Require Initial frame $I_0$, prompt $\ctxt$, length $N$
  \Ensure Generated sequence $\hat{I}_{1:N-1}$
  \State $\pi \leftarrow \textsc{BisectionOrder}(N)$;\; $\cG \leftarrow \{0\}$;\; $\hat{I}_0 \leftarrow I_0$
  \For{$t \in \pi$}
    \alglinecomment{Lossless $I_0$ + up to $4$ nearest neighbors}
    \State $\cW_t \leftarrow \textsc{SelectWindow5}(\cG, t, N)$
    \alglinecomment{Stage~1 Base VLM + deterministic script executor}
    \State $(S_t, \cP_t^{\mathrm{extra}}, \Evlm) \leftarrow f_\theta(\cW_t, \ctxt, t, N)$
    \State $\Imac \leftarrow \cE(S_t, \cW_t)$
    \If{\painttok $\notin S_t$}
      \State $\hat{I}_t \leftarrow \Imac$ \Comment{Exact; skip Stage~2}
    \Else \Comment{Stage~2 \textup{\painter} (\cref{alg:multiround})}
      \State $\cP_t \leftarrow \textsc{UnionPalette}(I_0, \cW_t, \Imac, \cP_t^{\mathrm{extra}})$
      \State $\hat{I}_t \leftarrow \textsc{MultiRoundUpdate}($
      \Statex \hspace{\algorithmicindent}\hspace{\algorithmicindent}\hspace{\algorithmicindent}$\Imac, \cW_t, \cP_t, \Evlm, t, N)$
    \EndIf
    \State $\cG \leftarrow \cG \cup \{t\}$
  \EndFor
  \State \Return $(\hat{I}_1, \dots, \hat{I}_{N-1})$
\end{algorithmic}
\end{algorithm}

\section{Detailed Training Objectives}
\label[appendix]{app:training_losses}

This appendix details the Stage~2 loss equations (\cref{sec:training}; Stage~1 uses \cref{eq:code_loss}), dual-branch masking, Phase~1 augmentations, and Phase~3 training details.

\subsection{Stage~2 Loss Functions}
Let $\mathcal{V} = \{0,\dots,H{-}1\}\times\{0,\dots,W{-}1\}$ be the valid (non-padded) canvas pixels, $Y$ the palette-indexed input canvas, $Y_{\mathrm{gt}}$ the ground-truth canvas, and $M_{\mathrm{diff}}(u) = \indicator[Y(u) \neq Y_{\mathrm{gt}}(u)]$.
Write $q_u(j) \coloneqq \pcol(u)[j]$ for the predicted probability of palette slot $j \in \{0,\dots,|\cP_t|{-}1\}$ with normalized RGBA color $\cvec_j = (\mathbf{r}_j, \alpha_j) \in [0,1]^4$, and $y_u = Y_{\mathrm{gt}}(u)$ for the ground-truth slot.
The four terms of $\cL_{\mathrm{paint}} = \cL_{\mathrm{gate}} + \cL_{\mathrm{color}} + \cL_{\mathrm{bg}} + \lambda_{\mathrm{edge}}\cL_{\mathrm{edge}}$ ($\lambda_{\mathrm{edge}}{=}0.25$, \cref{eq:painter_loss}) are defined as follows:
\begin{enumerate}[leftmargin=1.3em, itemsep=4pt, topsep=2pt]
  \item \textbf{Edit-gate BCE ($\cL_{\mathrm{gate}}$):} binary cross-entropy supervising $p_{\mathrm{edit}}$ to detect draft mismatches (applied only on clean unmasked samples in \cref{app:masking}):
  \begin{smallmath}%
  \begin{equation}
    \label{eq:app_lgate}
    \begin{aligned}
      \cL_{\mathrm{gate}} &= -\tfrac{1}{|\mathcal{V}|}\!\sum_{u \in \mathcal{V}} \Bigl[ M_{\mathrm{diff}}(u)\log p_{\mathrm{edit}}(u) \\
                          &\quad + (1{-}M_{\mathrm{diff}}(u))\log(1{-}p_{\mathrm{edit}}(u)) \Bigr].
    \end{aligned}
  \end{equation}%
  \end{smallmath}%

  \item \textbf{Color-metric discrete loss ($\cL_{\mathrm{color}}$):} evaluated on the supervised pixel set $\mathcal{S}_{\mathrm{color}}$ (mismatched pixels $M_{\mathrm{diff}}(u){=}1$, plus masked pixels when masking is active in \cref{app:masking}).
  Compositing each color onto neutral paper $\mathbf{b}_{\mathrm{paper}} = (246, 244, 238)/255$ via $\tilde{\mathbf{r}}_j = \alpha_j \mathbf{r}_j + (1{-}\alpha_j)\mathbf{b}_{\mathrm{paper}}$, we define the alpha-aware $L_1$ distance $d_{\mathrm{RGBA}}(\cvec_i, \cvec_j) \in [0,1]$ ($0$ if $i{=}j$):
  \begin{smallmath}%
  \begin{equation}
    \label{eq:app_drgba}
    \begin{aligned}
      &d_{\mathrm{RGBA}}(\cvec_i, \cvec_j) = \\
      &\begin{cases}
        \tfrac{1}{3}\norm{\mathbf{r}_i - \mathbf{r}_j}_1, & \alpha_i{=}\alpha_j{=}1, \\
        \max\!\bigl(|\alpha_i{-}\alpha_j|,\, \tfrac{1}{3}\norm{\tilde{\mathbf{r}}_i{-}\tilde{\mathbf{r}}_j}_1\bigr), & \text{else}.
      \end{cases}
    \end{aligned}
  \end{equation}%
  \end{smallmath}%
  With $d_{u,j} \coloneqq d_{\mathrm{RGBA}}(\cvec_j, \cvec_{y_u})$ and soft targets $p_u^*(j) \propto \exp(-d_{u,j}/\tau_{\mathrm{soft}})$ ($\tau_{\mathrm{soft}}{=}0.03$), $\cL_{\mathrm{color}}$ sums hard CE, soft CE, and expected color distance ($\alpha_{\mathrm{soft}}{=}0.05$, $w_{\mathrm{dist}}{=}0.35$):
  \begin{smallmath}%
  \begin{equation}
    \label{eq:app_lcol}
    \begin{aligned}
      \cL_{\mathrm{color}} &= (1{-}\alpha_{\mathrm{soft}})\,\cL_{\mathrm{CE,hard}} + \alpha_{\mathrm{soft}}\,\cL_{\mathrm{CE,soft}} \\
                           &\quad + w_{\mathrm{dist}}\,\cL_{\mathrm{dist}},
    \end{aligned}
  \end{equation}%
  \end{smallmath}%
  where sums run over $u \in \mathcal{S}_{\mathrm{color}}$ and $j \in \{0,\dots,|\cP_t|{-}1\}$:
  \begin{smallmath}%
  \begin{align}
    \cL_{\mathrm{CE,hard}} &= -\tfrac{1}{|\mathcal{S}_{\mathrm{color}}|}\sum_{u} \log q_u(y_u), \label{eq:app_lce_hard} \\
    \cL_{\mathrm{CE,soft}} &= -\tfrac{1}{|\mathcal{S}_{\mathrm{color}}|}\sum_{u}\sum_{j} p_u^*(j)\log q_u(j), \label{eq:app_lce} \\
    \cL_{\mathrm{dist}} &= \tfrac{1}{|\mathcal{S}_{\mathrm{color}}|}\sum_{u}\sum_{j} q_u(j)\,d_{u,j}. \label{eq:app_ldist}
  \end{align}%
  \end{smallmath}%
  Keeping $\alpha_{\mathrm{soft}}$ and $w_{\mathrm{dist}}$ small penalizes distant color errors more than nearby shades without blurring crisp $1$-px outlines.

  \item \textbf{Background alpha-leak loss ($\cL_{\mathrm{bg}}$):} let $\mathcal{B}_{\mathrm{bg}} = \{u \in \mathcal{V} \mid \alpha_{y_u} \le 10/255\}$ be ground-truth transparent pixels, split via a $2$-px foreground dilation into near-boundary $\mathcal{B}_{\mathrm{near}}$ and far $\mathcal{B}_{\mathrm{far}}$.
  With predicted opaque probability $p_{\mathrm{fg}}(u) = \sum_{j:\,\alpha_j > 10/255} q_u(j)$ and mean background leak $\bar{r}_{\mathrm{bg}} = \frac{1}{|\mathcal{B}_{\mathrm{bg}}|}\sum_{u \in \mathcal{B}_{\mathrm{bg}}} p_{\mathrm{fg}}(u)$, we penalize both per-pixel opacity and frame-level halo excess:
  \begin{smallmath}%
  \begin{equation}
    \label{eq:app_lbg}
    \begin{aligned}
      \cL_{\mathrm{bg}} &= \tfrac{1}{|\mathcal{B}_{\mathrm{bg}}|}\!\sum_{u \in \mathcal{B}_{\mathrm{bg}}} w_{\mathrm{bg}}(u)\bigl({-}\log(1{-}p_{\mathrm{fg}}(u){+}\epsilon)\bigr) \\
                        &\quad + w_{\mathrm{cliff}}\,\max\!\bigl(0,\; \bar{r}_{\mathrm{bg}} - \delta_{\mathrm{cliff}}\bigr),
    \end{aligned}
  \end{equation}%
  \end{smallmath}%
  with $w_{\mathrm{bg}}{=}3.0$ on $\mathcal{B}_{\mathrm{near}}$, $1.5$ on $\mathcal{B}_{\mathrm{far}}$, $w_{\mathrm{cliff}}{=}5.0$, $\delta_{\mathrm{cliff}}{=}0.01$, and $\epsilon{=}10^{-6}$ ($0$ when $\mathcal{B}_{\mathrm{bg}}{=}\emptyset$).

  \item \textbf{$1$-px RGBA edge gradient loss ($\cL_{\mathrm{edge}}$):} with expected color $\hat{\mathbf{C}}(u) = \sum_{j=0}^{|\cP_t|-1} q_u(j)\,\cvec_j$ and ground truth $\mathbf{C}_{\mathrm{gt}}(u) = \cvec_{y_u}$, we match horizontal ($\mathcal{V}_x$) and vertical ($\mathcal{V}_y$) forward pixel differences $\nabla_x, \nabla_y$:
  \begin{smallmath}%
  \begin{equation}
    \label{eq:app_ledge}
    \begin{aligned}
      \cL_{\mathrm{edge}} &= \tfrac{1}{4|\mathcal{V}_x|}\sum_{u \in \mathcal{V}_x}\norm{\nabla_x \hat{\mathbf{C}}(u) - \nabla_x \mathbf{C}_{\mathrm{gt}}(u)}_1 \\
                          &\quad + \tfrac{1}{4|\mathcal{V}_y|}\sum_{u \in \mathcal{V}_y}\norm{\nabla_y \hat{\mathbf{C}}(u) - \nabla_y \mathbf{C}_{\mathrm{gt}}(u)}_1.
    \end{aligned}
  \end{equation}%
  \end{smallmath}%
\end{enumerate}

\subsection{Dual-Branch Masking}
\label[appendix]{app:masking}
If \painter only saw clean drafts during training, it could lazily copy input pixels instead of learning to draw missing anatomy; conversely, if every sample were masked, the edit gate could cheat by reading the \codesm{[MASK]} flag rather than inspecting pixel errors.
We therefore split each mini-batch ($B \ge 2$) into two branches in one forward pass:
\begin{enumerate}[leftmargin=1.3em, itemsep=2pt, topsep=2pt]
  \item \textbf{Clean branch ($30\%$):} passes $Y$ unmasked ($\mathcal{M}_{\mathrm{in}} = \emptyset$, channel~$4 \equiv 0$ in \cref{tab:app_12ch}), matching inference, supervising $\cL_{\mathrm{gate}}$ without mask leakage, and computing $\cL_{\mathrm{color}}$ over mismatched pixels $\mathcal{S}_{\mathrm{color}} = \{u \in \mathcal{V} \mid M_{\mathrm{diff}}(u){=}1\}$.
  \item \textbf{Masked branch ($70\%$):} draws a cosine masking rate $\gamma = \cos(\tfrac{\pi}{2}\rho)$ with $\rho \sim \mathrm{Uniform}(0,1)$ following MaskGIT~\citep{chang2022maskgit}, masks pixels with $M_{\mathrm{diff}}(u){=}1$ with probability $\gamma$ (at least one pixel per sample), and masks $5\%$ of unedited foreground-adjacent pixels ($3{\times}3$ dilation of $Y > 0$) to train false-positive recovery. Masked pixels $\mathcal{M}_{\mathrm{in}}$ receive the learned \codesm{[MASK]} embedding and channel~$4 = 1$, with $\mathcal{S}_{\mathrm{color}} = \{u \in \mathcal{V} \mid M_{\mathrm{diff}}(u){=}1 \lor u \in \mathcal{M}_{\mathrm{in}}\}$.
\end{enumerate}

\subsection{Phase~1 Pretraining Augmentations}
From the training split, we apply four online augmentations to generate $300\text{K}{+}$ sprite-editing states: cyclic phase shifts (re-indexing each cycle from a random start frame $s$, $I'_m = I_{(s+m)\bmod N}$), horizontal flipping and temporal reversal, synchronized HSV palette jitter, and synthetic draft corruption $\mathcal{T}$.
Under $\mathcal{T}$, each draft $\tilde{Y}^{(0)}$ receives a shifted reference ($20\%$), $1\text{--}2$ random transparent cutouts ($30\%$), a $(\pm 1, \pm 1)$ global shift ($15\%$), sparse $4\%$ foreground color flips ($15\%$), or stays untouched ($20\%$).
Independently, $30\%$ of samples drop extra colors absent from $I_0$ and $\tilde{Y}^{(0)}$---snapping targets to the nearest surviving palette slot---so \painter learns graceful extra-color fallback.

\subsection{Phase~3 Schedule and Checkpoints}
For Phase~3 scheduled sampling (\cref{sec:training}), roll-in depth $k \in \{0,1,2,3,4\}$ is drawn from $P(k) = [0.30, 0.25, 0.20, 0.15, 0.10]$ with per-round simulation threshold $\tau_{\mathrm{sim}} \in \{0.35, 0.50, 0.65\}$, while keeping $f_\theta$ (and its hidden states $\Evlm$) frozen.
Checkpoints are selected by multi-mask validation edit-gate F1 and top-$1$ accuracy (Phase~1), minimum validation script cross-entropy (Step~2a), and maximum $76$-animation validation rollout $S_{\mathrm{anim}}$ (Step~2b and Phase~3).

\section{Evaluation and Extended Results}
\label[appendix]{app:eval_metrics}

This appendix details the animation score $S_{\mathrm{anim}}$ (\cref{sec:exp_eval_hparams}), evaluation decoding with frame pre- and post-processing (\cref{tab:main_results}), and paired bootstrap significance tests.

\subsection{Evaluation Metric}
\begin{table*}[t]
  \centering
  \footnotesize
  \setlength{\tabcolsep}{8pt}
  \renewcommand{\arraystretch}{1.12}
  \begin{tabular}{@{}lcccc@{}}
    \toprule
    \textbf{Paired Comparison (Greedy)} & $\bm{\Delta}$ \textbf{Macro} & \textbf{95\% Paired CI} & $\bm{p}_{\mathrm{boot}}$ & \textbf{Wins} \\
    \midrule
    \method ($8$B) vs.\ TransPixeler (+post-proc) & $+20.16$ & $[+16.53, +23.92]$ & $<10^{-4}$ & $41/44$ \\
    \method ($2$B) vs.\ TransPixeler (+post-proc) & $+17.77$ & $[+14.23, +21.49]$ & $<10^{-4}$ & $34/44$ \\
    \method ($8$B) vs.\ Gemini~4~Neon (Agent) & $+22.69$ & $[+19.12, +26.58]$ & $<10^{-4}$ & $35/44$ \\
    \method ($8$B) vs.\ OmniGen2 (+post-proc) & $+23.85$ & $[+20.70, +27.21]$ & $<10^{-4}$ & $40/44$ \\
    \midrule
    \method ($8$B) vs.\ w/o \painter (Stage~1 only) & $+12.54$ & $[+9.98, +15.36]$ & $<10^{-4}$ & $33/44$ \\
    \method ($8$B) vs.\ Monolithic single-VLM & $+10.46$ & $[+7.22, +14.01]$ & $<10^{-4}$ & $37/44$ \\
    \method ($8$B) vs.\ \method ($2$B) & $+2.38$ & $[+0.66, +4.18]$ & $0.0024$ & $26/44$ \\
    \bottomrule
  \end{tabular}
  \caption{\textbf{Game-stratified paired bootstrap significance tests ($B{=}10{,}000$, $44$ test animations across $11$ games).} Every primary baseline and ablation margin yields $p_{\mathrm{boot}} < 10^{-4}$.}
  \label{tab:app_bootstrap}
\end{table*}

Our animation score $S_{\mathrm{anim}} = 100 \cdot s_{\mathrm{pres}} \cdot (0.15 + 0.85\,s_{\mathrm{act}})$ (\cref{sec:exp_eval_hparams}) multiplies preservation $s_{\mathrm{pres}}$ and action $s_{\mathrm{act}}$ over premultiplied RGBA frames $\tilde{I}_t$, frame differences $\Delta_t = \tilde{I}_t - \tilde{I}_{t-1}$, and motion masks $\mathcal{M}(\Delta_t)$ (\cref{app:eval_proc}).

\mypara{Preservation Factor ($s_{\mathrm{pres}} \in [0, 1]$)}
Across generated frames $t \in \{1,\dots,N{-}1\}$, $s_{\mathrm{pres}}$ combines:
\begin{enumerate}[leftmargin=1.3em, itemsep=4pt, topsep=2pt]
  \item \textbf{Engineering cleanliness ($s_{\mathrm{eng}}$):} combines initial-frame error ($\mathrm{L1}_{I_0}$, mean premultiplied $L_1$ error on frame~$0$), background alpha-leak rate ($r_{\mathrm{bg}}$, fraction of ground-truth transparent pixels predicted with $A > 10$), and out-of-palette rate ($r_{\mathrm{oop}}$, fraction of predicted foreground pixels exceeding $L_\infty$ tolerance $\tau_{\mathrm{pal}}$ from $\cP_0$, with $\tau_{\mathrm{pal}}{=}0$ on the $9$ crisp games and $15$ on \emph{Stardew Valley} and \emph{Infectonator~HC}):
  \begin{smallmath}%
  \begin{equation}
    \begin{aligned}
      s_{\mathrm{eng}} &= 0.40\,\mathrm{clip}_{[0,1]}\!\bigl(1{-}\tfrac{\mathrm{L1}_{I_0}}{0.10}\bigr) + 0.25(1{-}r_{\mathrm{oop}}) \\
                       &\quad + 0.35\,\mathrm{clip}_{[0,1]}\!\bigl(1{-}\tfrac{r_{\mathrm{bg}}}{0.10}\bigr).
    \end{aligned}
  \end{equation}%
  \end{smallmath}%

  \item \textbf{Stationary-region stability ($s_{\mathrm{stat}}$):} over ground-truth stationary pixels $\neg \mathcal{M}(\Delta_t^{\mathrm{gt}})$ and premultiplied predictions $\tilde{\hat{I}}_t$, penalizes mean drift $d_{\mathrm{drift}}$ ($|\tilde{\hat{I}}_t - \tilde{I}_t|$) and adjacent-frame flicker $d_{\mathrm{flicker}}$ ($|\tilde{\hat{I}}_t - \tilde{\hat{I}}_{t-1}|$):
  \begin{smallmath}%
  \begin{equation}
    s_{\mathrm{stat}} = 0.5\,e^{-15\,d_{\mathrm{drift}}} + 0.5\,e^{-15\,d_{\mathrm{flicker}}}.
  \end{equation}%
  \end{smallmath}%

  \item \textbf{Character identity ($s_{\mathrm{id}}$):} combines frozen DINOv2-Base~\citep{oquab2024dinov2} foreground cosine similarity ($\mathrm{sim}_{\mathrm{DINO}}$, evaluated on foreground crops upscaled without blurring onto neutral gray) with foreground alpha silhouette IoU ($\mathrm{IoU}_{\mathrm{fg}}$):
  \begin{smallmath}%
  \begin{equation}
    s_{\mathrm{id}} = 0.65\,\mathrm{clip}_{[0,1]}\!\bigl(\tfrac{\mathrm{sim}_{\mathrm{DINO}}{-}0.50}{0.50}\bigr) + 0.35\,\mathrm{IoU}_{\mathrm{fg}}.
  \end{equation}%
  \end{smallmath}%
\end{enumerate}
These combine into $s_{\mathrm{pres}} = 0.30\,s_{\mathrm{eng}} + 0.35\,s_{\mathrm{stat}} + 0.35\,s_{\mathrm{id}}$ (renormalizing weights whenever an animation has no transparent or stationary pixels).

\mypara{Action Factor ($s_{\mathrm{act}} \in [0, 1]$)}
Over moving transitions $t \in \{1,\dots,N{-}1\}$ with motion union $\mathcal{U}_t = \mathcal{M}(\Delta_t^{\mathrm{gt}}) \cup \mathcal{M}(\Delta_t^{\mathrm{pred}})$, $s_{\mathrm{act}}$ averages pixel and perceptual motion accuracy equally ($s_{\mathrm{act}} = 0.50\,s_{\mathrm{dyn}} + 0.50\,s_{\mathrm{perc}}$):
\begin{enumerate}[leftmargin=1.3em, itemsep=1pt, parsep=0pt, topsep=1pt]
  \item \textbf{Pixel motion fidelity ($s_{\mathrm{dyn}}$):} combines motion-mask IoU ($\mathrm{IoU}_{\mathrm{mot}}$, between $\mathcal{M}(\Delta_t^{\mathrm{gt}})$ and $\mathcal{M}(\Delta_t^{\mathrm{pred}})$) with mean dynamic delta fidelity ($\mathrm{fid}_{\mathrm{dyn}}$, averaging $\mathrm{fid}_t$ over moving steps):
  \begin{smallmath}%
  \begin{equation}
    \begin{aligned}
      \mathrm{fid}_t &= \max\!\left(-1, 1{-}\frac{\sum_{u \in \mathcal{U}_t}\!\norm{\Delta_t^{\mathrm{pred}}(u){-}\Delta_t^{\mathrm{gt}}(u)}_1}{\sum_{u \in \mathcal{U}_t}\!\norm{\Delta_t^{\mathrm{gt}}(u)}_1}\right), \\
      s_{\mathrm{dyn}} &= 0.45\,\mathrm{IoU}_{\mathrm{mot}} + 0.55\,\max(0,\; \mathrm{fid}_{\mathrm{dyn}}).
    \end{aligned}
  \end{equation}%
  \end{smallmath}%

  \item \textbf{Copy-$I_0$-anchored perceptual motion ($s_{\mathrm{perc}}$):} on padded crops around $\mathcal{U}_t$ (upscaled without blurring), measures VGG \textsc{LPIPS}~\citep{zhang2018lpips} ($d_{\mathrm{LPIPS}}$) and \textsc{DreamSim}~\citep{fu2023dreamsim} ($d_{\mathrm{Dream}}$) relative to static copy-$I_0$ ($d_{\mathrm{LPIPS}}^{\mathrm{copy}}, d_{\mathrm{Dream}}^{\mathrm{copy}}$):
  \begin{smallmath}%
  \begin{equation}
    \begin{aligned}
      s_{\mathrm{perc}} &= 0.5\,\phi(d_{\mathrm{LPIPS}}, d_{\mathrm{LPIPS}}^{\mathrm{copy}}) \\
                        &\quad + 0.5\,\phi(d_{\mathrm{Dream}}, d_{\mathrm{Dream}}^{\mathrm{copy}}), \\
      \phi(d, b) &= \mathrm{clip}_{[0,1]}\!\left(1 - \frac{d}{b + 10^{-6}}\right).
    \end{aligned}
  \end{equation}%
  \end{smallmath}%
  Anchoring against static copy-$I_0$ ensures that repeating $I_0$ without moving scores $0$ on $s_{\mathrm{perc}}$.
\end{enumerate}
Multiplying $s_{\mathrm{pres}}$ and $s_{\mathrm{act}}$ prevents gaming: static $I_0$ copies cap near $15$, while blurry animations that leak alpha or break the palette suffer low $s_{\mathrm{pres}}$.

\subsection{Decoding and Processing}
\label[appendix]{app:eval_proc}
\mypara{Evaluation Decoding}
Under closed-loop rollout (\cref{sec:exp_eval_hparams}), \textbf{Greedy} uses deterministic decoding ($T_{\mathrm{vlm}}{=}0,\, T_{\mathrm{painter}}{=}0$), whereas \textbf{Best-of-5} draws $5$ rollouts with validation-tuned sampling ($T_{\mathrm{vlm}}{=}1.0$, $\text{top-}p{=}0.95$, $T_{\mathrm{painter}}{=}0.8$) for \method and $5$ independent random noise seeds (under identical post-processing) for each fine-tuned diffusion baseline.

\mypara{Frame Preprocessing}
Before computing $S_{\mathrm{anim}}$, each frame passes three lightweight steps:
\begin{enumerate}[leftmargin=1.3em, itemsep=1pt, topsep=1pt]
  \item \textbf{Premultiplied RGBA ($\tilde{I}_t \in [0, 1]^{H \times W \times 4}$):} sets $\tilde{I}_{t, \alpha} = A_t / 255$ and $\tilde{I}_{t, \mathrm{rgb}} = (I_{t, \mathrm{rgb}} / 255) \odot \tilde{I}_{t, \alpha}$ so invisible RGB values inside transparent pixels are zeroed out.
  \item \textbf{Motion mask ($\mathcal{M}(\Delta_t)$):} from adjacent-frame difference $\Delta_t = \tilde{I}_t - \tilde{I}_{t-1}$, marks a pixel as moving if $\max_{c} |\Delta_t(u, c)| > 15/255$.
  \item \textbf{Alpha thresholds:} labels pixels with $A \le 10$ as transparent and pixels with $A > 20$ as opaque.
\end{enumerate}

\mypara{Baseline Post-Processing (\emph{+post-proc})}
Because continuous diffusion baselines produce soft alpha halos, chroma-key fringes, and off-palette anti-aliasing, \cref{tab:main_results} reports their post-processed outputs (using no ground-truth target frames): exact $I_0$ restoration on frame~$0$, hard alpha binarization with enclosed chroma-key hole cleanup, nearest-color snapping onto $\cP_0$, and temporal flicker cleanup.
This lifts raw Greedy scores from $7.23 \to 18.49$ (CogVideoX1.5-5B-I2V), $20.09 \to 27.07$ (OmniGen2), and $26.57 \to 30.76$ (TransPixeler).

\subsection{Bootstrap Significance Tests}
To test significance on the $44$-animation ($11$-game) test set, we resample animations with replacement within each game ($B{=}10{,}000$ paired bootstrap draws) and recompute the $11$-game macro average on shared draws (\cref{tab:app_bootstrap}).
All primary baseline and ablation margins exceed $+10$ points with $p_{\mathrm{boot}} < 10^{-4}$ (zero of $10{,}000$ draws $\le 0$), and $8$B significantly outperforms $2$B ($+2.38$, $p_{\mathrm{boot}}{=}0.0024$).

\clearpage
\section{Qualitative Test Comparisons}
\label[appendix]{app:qualitative}

\begin{figure*}[t!]
  \centering
  \includegraphics[width=0.86\textwidth]{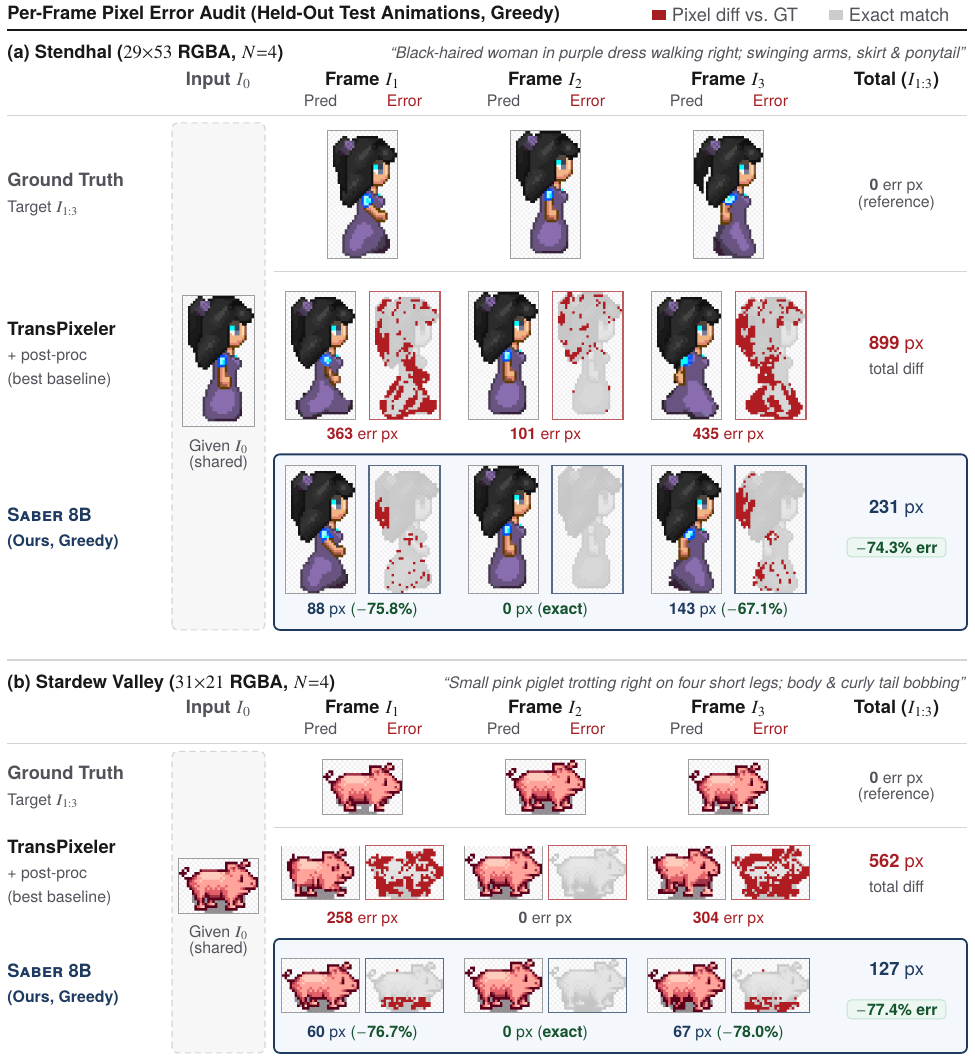}
  \caption{\textbf{Per-frame qualitative comparison on two held-out test animations (Greedy).} Alongside Ground Truth and $I_0$, frames $I_1$--$I_3$ pair each prediction (\emph{Pred}) with its error map (\emph{Error}; red = mismatch, gray = exact).}
  \label{fig:app_qualitative}
\end{figure*}

\Cref{fig:app_qualitative} audits all frames ($I_0$--$I_3$) of two held-out test animations---a tall humanoid walk cycle (\emph{Stendhal}, $29{\times}53$) and a quadruped walk cycle (\emph{Stardew Valley}, $31{\times}21$)---comparing \method ($8$B, Greedy) against our strongest baseline (\textbf{TransPixeler (+post-proc)}, $30.76$ in \cref{tab:main_results}).

\newpage
\noindent Even after palette snapping, video diffusion suffers from contour drift ($101$ error pixels on neutral frame $I_2$ of \emph{Stendhal}) and body distortion (warping the piglet's snout, torso, and tail in \emph{Stardew Valley}).
By contrast, \method keeps static regions and neutral frames exact ($0$ error pixels on $I_2$) via Stage~1 macro reuse and limits Stage~2 edits to moving limbs, cutting total pixel errors across $I_1$--$I_3$ by \textbf{$-74.3\%$} ($899 \to 231$\,px) and \textbf{$-77.4\%$} ($562 \to 127$\,px).

\clearpage
\section{Inference Acceleration Details}
\label[appendix]{app:inference_accel}

\begin{table*}[t!]
  \centering
  \footnotesize
  \setlength{\tabcolsep}{5.5pt}
  \renewcommand{\arraystretch}{1.24}
  \begin{tabular}{@{}llccccccc@{}}
    \toprule
    \textbf{Setting} & \textbf{VLM / \painter} & \makecell{\textbf{Prefill+ViT}\\(s)} & \makecell{\textbf{Decode}\\(s)} & \makecell{\textbf{Painter}\\(s)} & \makecell{\textbf{Total}\\(s)} & \textbf{tok/fwd} & \makecell{\textbf{VRAM}\\(GB)} & $\bm{S_{\mathrm{anim}}}$ \\
    \midrule
    \method 2B ($B{=}1$)  & W8A16 / BF16+INT8 & 4.40  & 13.74 & 4.12 & 22.38 & 4.56  & 13.1 & 49.52 \\
    \method 2B ($B{=}32$) & W8A8 / BF16+INT8  & 3.26  & 3.68  & 2.20 & 9.21  & 33.76 & 15.3 & 47.91 \\
    \midrule
    \method 8B ($B{=}1$)  & W8A16 / BF16+INT8 & 12.20 & 34.82 & 4.16 & 51.32 & 4.66  & 18.8 & 50.03 \\
    \method 8B ($B{=}32$) & W8A8 / BF16       & 9.90  & 9.76  & 2.73 & 22.46 & 27.78 & 20.3 & 49.32 \\
    \bottomrule
  \end{tabular}
  \caption{\textbf{End-to-end RTX~3090 ($24$\,GB) latency breakdown, VRAM, and test score across all $44$ test animations ($3$-run medians, $K{=}2$).} Times are $44$-animation totals (CPU script execution takes ${\le}0.07$\,s); \emph{tok/fwd} is mean accepted Stage~1 tokens per VLM decode step.}
  \label{tab:app_speed_breakdown}
\end{table*}

\mypara{Benchmarking Setup and INT8 Quantization}
All timings in \cref{tab:speed} and \cref{tab:app_speed_breakdown} are $3$-run medians on one NVIDIA RTX~3090 ($24$\,GB) across all $44$ held-out test animations ($188$ generated frames, $K{=}2$, $\tau{=}0.75$, Greedy decoding).
Caches and buffers are cleared between animations so zero cross-animation reuse occurs, and all quantization scales and n-gram statistics are calibrated strictly on the training split.
To fit the $8$B VLM inside $24$\,GB VRAM without losing pixel fidelity, we merge LoRA weights offline and apply SmoothQuant INT8 quantization sequentially layer by layer to stay well below $24$\,GB.
All quantized weights and activations remain at ${\ge}\text{INT8}$, while the $4$-channel RGBA patch embedding stays in FP32 so discrete pixel inputs remain exact.

\newpage
\mypara{Stage~1 and Stage~2 Speedups}
In Stage~1, an intra-animation KV cache reuses the shared prompt and earlier-frame context across bisection steps.
Because macro scripts are short (${\sim}62$ tokens/frame) and repeat similar helper calls, a lossless greedy n-gram speculative drafter proposes multi-token continuations and verifies them in parallel, accepting $4.6$ tokens/forward at $B{=}1$ and $28$--$34$ at $B{=}32$ ($44/44$ valid animations).
In Stage~2, \painter fuses small normalization and activation layers via custom Triton kernels, reuses frame-invariant tensors ($\Kpal, \Kpal^{\mathrm{enc}}, Z_{\mathrm{refs}}^{1/4}, \gcond$) across editing rounds, and executes both stages under CUDA graphs with length-sorted batching (\cref{tab:app_speed_breakdown}).
At $B{=}1$, VLM decoding runs in W8A16 (BF16 activations) and retains $98.3\%$ of BF16 quality on $8$B ($50.03$ vs.\ $50.92$); at $B{=}32$, decoding switches to W8A8 (INT8 activations) for higher Tensor Core throughput, trading a small score drop ($-0.71$ on $8$B, $-1.61$ on $2$B) for $2.3\times$--$2.4\times$ faster batching.

\end{document}